\documentclass[10pt,twocolumn,letterpaper]{article}
\pdfinfoomitdate=1 \pdftrailerid{} \pdfsuppressptexinfo=-1

\usepackage[pagenumbers]{preprint}      %

\usepackage{colortbl}
\usepackage{pifont}

\definecolor{linkblue}{rgb}{0.21,0.49,0.74}
\usepackage[pagebackref,breaklinks,colorlinks,allcolors=linkblue]{hyperref}
\usepackage{orcidlink} %

\title{What Repeats Is Heritable: Finding Latent Phenotypes in Image Embeddings of Replicated Field Trials}

\author{Mike Boss$^{1,*}$\,\orcidlink{0000-0002-7234-3796}
  \qquad
  Michele Volpi$^{2}$\,\orcidlink{0000-0003-2771-0750}
  \qquad
  Lukas Roth$^{3}$\,\orcidlink{0000-0003-1435-9535}\\[0.5em]
  {\small $^{1}$Institute of Agricultural Sciences, ETH Zürich, Zürich, Switzerland}\\
  {\small $^{2}$Swiss Data Science Center, ETH Zurich and EPFL, Zürich, Switzerland}\\
  {\small $^{3}$Precision Phenotyping, Institute of Agricultural and Nutritional Sciences,}\\
  {\small Martin Luther University Halle-Wittenberg, Halle (Saale), Germany}\\[0.3em]
  {\small $^{*}$Corresponding author: \href{mailto:mike.boss@usys.ethz.ch}{\tt mike.boss@usys.ethz.ch}}
}

\begin{document}
\twocolumn[{%
    \renewcommand\twocolumn[1][]{#1}%
    \maketitle
    \begin{center}
  \includegraphics[width=\textwidth]{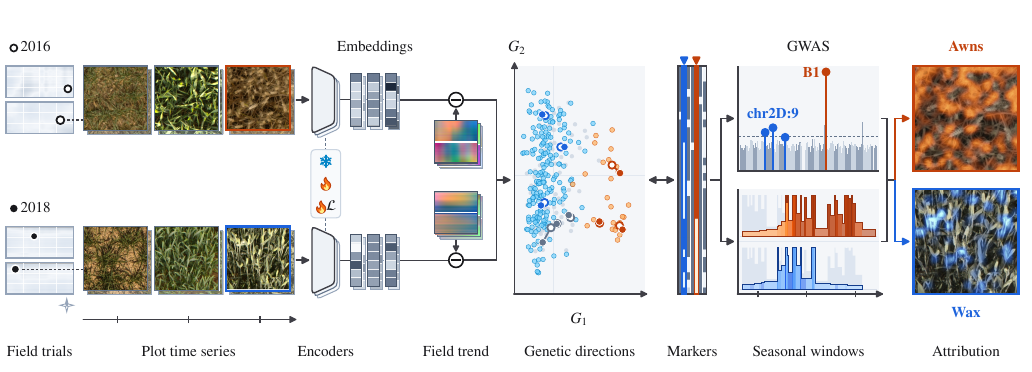}
  \captionsetup{type=figure}%
  \caption{%
    \textbf{What repeats across environments is heritable.}
    Weather and growth stage vary across environments, but genetic effects repeat.
    An encoder embeds each plot's image series, and spatial field trends are removed.
    Without labels or genetic markers, the directions along which genotypes correlate across environments, such as $G_1$ and $G_2$, isolate these effects.
    A genome-wide association study then tests these directions against the markers over seasonal windows to detect and date loci.
    Patch projections show where each locus is visible.%
  }
  \label{fig:teaser}
\end{center}
}]
\begin{abstract}
  Phenotyping platforms image crop genotypes every few days, but only a few predefined traits reach breeding.
  Image embeddings could serve as label-free latent phenotypes, but weather, light and growth stage dominate their variance.
  Our key insight is that in multi-environment trials, embedding directions along which genotypes correlate across seasons or sites isolate a heritable subspace.
  Their correlation on unseen genotypes and a held-out year ranks encoders without trait labels or genetic markers, in line with how well withheld markers predict genotype scores.
  A genome-wide association study of the directions over seasonal windows recovers planted effects and dates the genomic regions it finds.
  Across 34 frozen encoders on wheat, DINOv2 and DINOv3 lead most other families, and all but one detect a region near a gene for spikelet number, a trait the phenotyping platform never measures.
  In-domain training does not beat DINO encoders overall but captures wax-associated regions better and the spikelet-number region worse.
\end{abstract}
\section{Introduction}
\label{sec:intro}

Crop breeding selects plant varieties, or \emph{genotypes}, by their observed traits, and slow field measurement still limits breeding progress~\cite{arausTranslatingHighThroughputPhenotyping2018}.
Platforms image replicated plots of these genotypes every few days, but breeding mostly uses a few predefined traits such as plant height and heading date~\cite{murphyDeepLearningImageBased2024,ubbensLatentSpacePhenotyping2020}, leaving unlabelled heritable variation unused.

\emph{Latent phenotypes} learned from images avoid predefined traits~\cite{ubbensLatentSpacePhenotyping2020,gageInFieldWholePlantMaize2019}.
In the field, however, genotypes imaged on one date share weather, light and a similar growth stage, while the same genotype looks different in every season.
Principal components of image embeddings~\cite{kirchlerTransferGWASGWASImages2022,rakowskiTransferGWAST1weightedBrain2024,patelReviewSelfsupervisedImaging2026} therefore follow these high-variance nuisances.
Linear \emph{probes} fitted to predict traits from embeddings can overfit to local plot effects, so high probe accuracy does not show that an embedding captures genetic differences (\cref{sec:discussion}).
As in cell screens and clinical cohorts, an embedding must isolate the repeatable effect of each \emph{unit} across noisy \emph{replicates} and changing \emph{conditions} without labels or ground truth.

Multi-environment trials grow each genotype in several \emph{environments}, seasons or sites~\cite{smithAnalysisCropCultivar2005}.
In this design the units are genotypes, the conditions are environments and the replicates are plots.
Environmental effects, genotype-by-environment interaction and plot noise change from one environment to the next, and only stable genetic effects repeat.
Our key insight is that searching a seasonal embedding for \emph{genetic directions}, along which genotypes correlate across environments, isolates a heritable subspace (\cref{fig:teaser}).
As in person re-identification across camera views~\cite{liaoPersonReidentificationLocal2015}, matching one identity across conditions suppresses the nuisance shared within a scene, but the subspace captures continuous variation in many traits over developmental time rather than discrete identities.

\begin{figure*}[t]
  \centering
  \includegraphics[width=\textwidth]{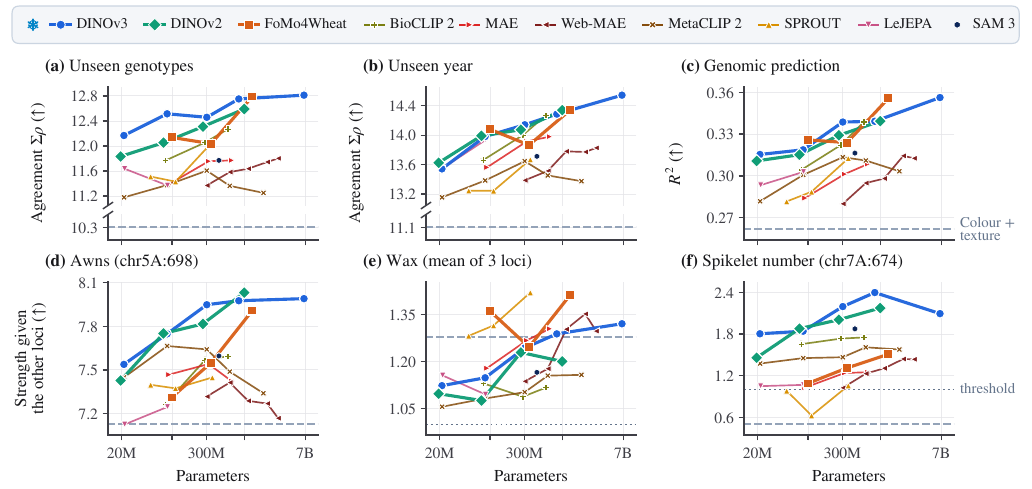}
  \caption{%
    \textbf{Agreement, genomic prediction and scan strength of 34 frozen encoders against model size.}
    \textbf{(a)}~Agreement on the 30 unseen genotypes, \textbf{(b)}~agreement in held-out 2019, \textbf{(c)}~five-fold genomic prediction $R^2$, and the highest GWAS scan strength (\cref{sec:scan}) over 516 seasonal windows, each given the other loci detected in it, at \textbf{(d)}~the B1 locus chr5A:698, \textbf{(e)}~the mean of three wax-associated loci and \textbf{(f)}~chr7A:674 near WAPO-A1, across 34 frozen encoders (\cref{sec:suppl-encoders}).
    Dashed lines mark the colour and texture floor, and dotted lines mark the threshold at 1.%
  }
  \label{fig:scaling}
\end{figure*}

Fitting the genetic directions needs only genotype identities, which platforms record across seasons~\cite{rothFIP10Data2025} even when \emph{genetic markers} are missing or confidential.
The correlation on unseen genotypes and in an unseen year ranks vision encoders without trait labels or markers, and \emph{genomic prediction} tests how well the withheld markers predict the genotype scores (\cref{fig:scaling}).
Over nested seasonal windows, a genome-wide association study (GWAS) on those markers detects and dates associated genomic regions, or \emph{loci}, while patch projections visually localize their effects in plots.

These components build on established methods: the directions solve correlated components analysis~\cite{parraCorrelatedComponentsAnalysis2019}, genomic prediction and GWAS use kinship mixed models~\cite{vanradenEfficientMethodsCompute2008,kangVarianceComponentModel2010}, and the cross-environment agreement loss adapts Barlow Twins~\cite{zbontarBarlowTwinsSelfSupervised2021}.
Our contribution is to use multi-condition experimental design to benchmark vision foundation models and to attribute heritable traits to loci and plot regions over the season without trait labels, with withheld markers and planted effects as independent checks.

Applied to multi-year wheat plot series~\cite{rothFIP10Data2025} with 34 frozen encoders and two in-domain self-supervised recipes, this design gives four contributions:
\begin{itemize}
  \item \textbf{Label-free evaluation of encoders by experimental design.}
    Cross-environment correlation separates genetic variance from interaction and noise better than principal components and ranks encoder families consistently with genomic prediction $R^2$ (\cref{sec:method,sec:exp-directions}).
  \item \textbf{Benchmark of frozen encoders from ten families.}
    Thirty-three of the 34 frozen backbones detect a chromosome 7A locus near WAPO-A1, a gene for spikelet number, which the phenotyping platform never measures and FIP~1.0 does not record.
    DINOv2 and DINOv3 gain modestly with size and lead most other families except at wax loci.
    Frozen DINOv2-G matches wheat-adapted FoMo4Wheat-G in agreement (\cref{sec:exp-loci}).
  \item \textbf{Seasonal timing and spatial localization of loci.}
    GWAS over developmental-time windows shows when each locus is detected and finds effects planted at known markers in their planted windows.
    Patch projections localize organ-level differences in plots (\cref{sec:exp-directions,sec:exp-loci,sec:exp-time}).
  \item \textbf{In-domain self-supervised training and a cross-environment agreement loss.}
    Frozen web-pretrained backbones stay strongest overall, although most of them score below colour and texture statistics on the mean of three wax-associated loci.
    Wheat-adapted FoMo4Wheat~\cite{hanFoMo4WheatReliableCrop2025} and self-supervised training on field images raise this mean but weaken the 7A locus.
    Adding the cross-environment agreement loss to fine-tuning raises agreement but weakens the 7A locus further (\cref{sec:exp-loci,sec:exp-ssl}).
\end{itemize}

\begin{table}[t]
  \centering
  \scriptsize
  \renewcommand{\arraystretch}{0.95}
  \setlength{\tabcolsep}{1.0pt}
  \newcommand{\cmark}{\textcolor{linkblue}{\ding{51}}}
  \newcommand{\xmark}{\textcolor{black!35}{\ding{55}}}
  \begin{tabular}{@{}l cccccc@{}}
    \toprule
    & No traits & Marker- & $G$ vs.\ & & Seasonal & Spatial \\
    Approach & in fit & free fit & $G{\times}E$ & GWAS & dating & attrib. \\
    \midrule
    Supervised traits~\cite{kronenbergTemperatureResponseWheat2021} & \xmark{} & \cmark{} & \cmark{} & \cmark{} & \cmark{} & \xmark{} \\
    PCA / AE GWAS~\cite{kirchlerTransferGWASGWASImages2022,rakowskiTransferGWAST1weightedBrain2024,trossDataDrivenDiscovery2024,sassonSelfsupervisedDXARepresentations2026} & \cmark{} & \cmark{} & \xmark{} & \cmark{} & \xmark{} & \cmark{} \\
    Marker-guided~\cite{talebContIGSelfsupervisedMultimodal2022,xieGeneticInfoMaxExploring2023} & \cmark{} & \xmark{} & \xmark{} & \cmark{} & \xmark{} & \xmark{} \\
    Per-feature GWAS~\cite{xieIGWASImagebasedGenomewide2024,davisEmbeddingsStandardizedSorghum2026} & \cmark{} & \cmark{} & \xmark{} & \cmark{} & \xmark{} & \xmark{} \\
    Same-plot metric~\cite{zhangComparingDeepLearning2022} & \cmark{} & \cmark{} & \xmark{} & \xmark{} & \xmark{} & \cmark{} \\
    Multi-env.\ AE~\cite{powadiDisentanglingGenotypeEnvironment2024,powadiEnhancingYieldPrediction2025} & \cmark{} & \cmark{} & \cmark{} & \xmark{} & \xmark{} & \xmark{} \\
    \rowcolor{linkblue!8}
    \textbf{Cross-env.\ (Ours)} & \cmark{} & \cmark{} & \cmark{} & \cmark{} & \cmark{} & \cmark{} \\
    \bottomrule
  \end{tabular}
  \caption{%
    \textbf{Latent-phenotyping and genetic-discovery approaches.}
    Prior approaches need trait labels or markers in the fit, mix genetic effects with genotype-by-environment interaction, or omit GWAS, seasonal dating or spatial attribution.%
  }
  \label{tab:related}
\end{table}
\section{Related work}
\label{sec:related}

\paragraph{Latent phenotypes and genes from embeddings.}
Latent space phenotyping separates predefined treatment groups~\cite{ubbensLatentSpacePhenotyping2020} along combinations termed cryptotypes~\cite{chitwoodRevealingPlantCryptotypes2015}, whereas unsupervised embeddings without genotype identities~\cite{gageInFieldWholePlantMaize2019} follow total variance.
Principal components or autoencoder features tested by GWAS in crops~\cite{trossDataDrivenDiscovery2024} and biobanks~\cite{kirchlerTransferGWASGWASImages2022,rakowskiTransferGWAST1weightedBrain2024,sassonSelfsupervisedDXARepresentations2026} inherit that ranking, so field axes track date, weather and growth stage (\cref{tab:related}).
ContIG~\cite{talebContIGSelfsupervisedMultimodal2022} and Genetic InfoMax~\cite{xieGeneticInfoMaxExploring2023} supervise encoders with markers and need held-out cohorts~\cite{patelReviewSelfsupervisedImaging2026}, while single-environment pedigree methods fit principal components of heritability, abbreviated PCH~\cite{ottPrincipalComponentsApproachBased1999}, father--offspring search~\cite{yuanDatadrivenTraitHeritabilitybased2023} or sibling matching~\cite{hoskens3DFacialPhenotyping2021}.
On field sorghum, metric learning across views of one plot beats marker CNNs~\cite{zhangComparingDeepLearning2022}, but matching plots within one trial confounds genetics with genotype-by-environment interaction and soil, and that study runs no GWAS\@.
Without markers in training, iGWAS~\cite{xieIGWASImagebasedGenomewide2024} pairs eyes from one visit and a sorghum study tests frozen DINOv2 leaf features~\cite{davisEmbeddingsStandardizedSorghum2026}.
Both test single coordinates at one time point, splitting distributed effects and keeping within-environment noise.
We instead fit a cross-environment subspace via correlated components analysis~\cite{parraCorrelatedComponentsAnalysis2019}, test its directions jointly in one GWAS, and check that this GWAS finds effects planted into images at known markers~\cite{kirchlerTransferGWASGWASImages2022}.

\paragraph{Temporal and multi-environment trial models.}
Quantitative genetics models longitudinal traits with splines, random regression and temperature response~\cite{verbylaModellingTemporalGenetic2021,xuGrowthDynamicsHeritability2021,kronenbergTemperatureResponseWheat2021,rothPhenomicsDataProcessing2022}, multi-environment trials with factor-analytic models~\cite{smithAnalysisCropCultivar2005}, and hyperspectral series with single-trial genetic factors~\cite{melsenImprovingGenomicPrediction2025,kunstLatentFactorApproach2026a}, all over named traits or spectral bands rather than embeddings.
Compositional autoencoders use genotype and environment identities without markers to split genotype, macro-environment and plot latents on leaf spectra~\cite{powadiDisentanglingGenotypeEnvironment2024} or satellite patches across four dates~\cite{powadiEnhancingYieldPrediction2025}, but learn the split in a reconstruction model for trait regression and do not benchmark frozen encoders or detect loci.

\paragraph{Self-supervised learning across conditions.}
Joint-embedding methods like DINO~\cite{caronEmergingPropertiesSelfsupervised2021,oquabDINOv2LearningRobust2024} and LeJEPA~\cite{balestrieroLeJEPAProvableScalable2025} keep what their views share~\cite{kugelgenSelfSupervisedLearningData2022,balestrieroProvingImprovingPlatonic2026}.
Pairing across seasons in remote sensing~\cite{manasSeasonalContrastUnsupervised2021,ayushGeographyAwareSelfSupervisedLearning2021}, labelled domains~\cite{mahajanDomainGeneralizationUsing2021}, or Cell Painting batches~\cite{haslumMetadataguidedConsistencyLearning2023,huangEfficientCellPainting2025} curbs condition bias.
Our cross-environment agreement loss belongs to the Deep CCA~\cite{andrewDeepCanonicalCorrelation2013} and Barlow Twins~\cite{zbontarBarlowTwinsSelfSupervised2021} family and pairs genotypes across environments at matched degree days.

\paragraph{Evaluating representations beyond downstream probes.}
High downstream accuracy does not guarantee that a model captures the underlying process in orbital and video mechanics~\cite{vafaWhatHasFoundation2025,tanWhatCanLatent2026} or weather forecasting~\cite{bonavitaLimitationsCurrentMachine2024}.
Mechanistic and concept probes~\cite{josephInterpretingPhysicsVideo2026,macmillanMechanisticUnderstandingDatadriven2025,shePiCoPhysicsInformedConcept2026} require simulated state labels, conservation laws or forward observation models unavailable for uncharacterized field traits.
We rank encoders by held-out agreement and verify the captured genetics separately with markers, reference traits and planted effects.
\section{Latent phenotypes from replicated trials}
\label{sec:method}

Given image time series of repeated units across spatial replicates and changing conditions, we seek embedding directions along which the units correlate across conditions (\cref{fig:teaser}).
In multi-environment field trials, genetic differences repeat across and within environments, and a mixed model separates cross-environment genetic effects from genotype-by-environment interaction and plot noise (\cref{sec:setting}).
The directions solve a generalized eigenproblem, and their correlation on held-out genotypes and environments ranks encoders without labels or markers (\cref{sec:genetic-directions}).

\begin{figure*}[t]
  \centering
  \includegraphics[width=\textwidth]{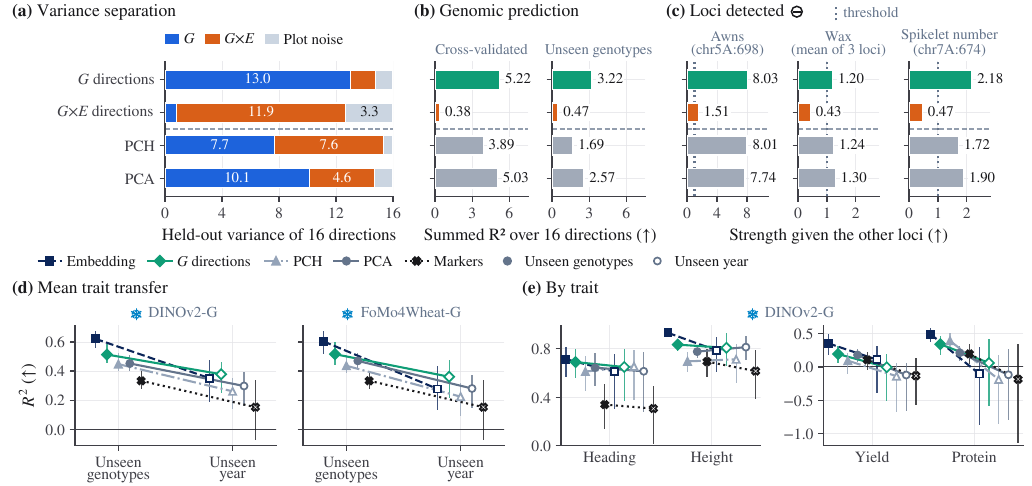}
  \caption{%
    \textbf{Subspace separation, genomic prediction, locus detection and trait transfer on giant frozen encoders.}
    \textbf{(a)}~Five-fold held-out variance of 16 directions on frozen DINOv2-G, split into genetic ($G$), interaction ($G{\times}E$) and plot noise (\cref{sec:suppl-pch}).
    \textbf{(b)}~Genomic prediction $R^2$ on DINOv2-G, summed over the directions of the 16 that permutation tests retain, cross-validated and on the 30 unseen genotypes.
    \textbf{(c)}~Highest scan strength over 516 seasonal windows on DINOv2-G, each given the other loci detected in it, at the B1 locus chr5A:698, the mean of the three wax-associated loci and chr7A:674, with the family-wise threshold at 1 (\cref{sec:scan}).
    \textbf{(d)}~Mean $R^2$ of ridge-regression trait probes for heading, height, yield and protein on DINOv2-G and FoMo4Wheat-G, on unseen genotypes in filled points and in held-out 2019 without 2019 images in open points, and \textbf{(e)}~per-trait $R^2$ on DINOv2-G, with 95\% bootstrap intervals.%
  }
  \label{fig:validation}
\end{figure*}

\subsection{Multi-environment trials}
\label{sec:setting}

A multi-environment trial grows each genotype across several environments, with replicate plots imaged repeatedly over the season.
An encoder $f$ maps each plot image to $\mathbb{R}^{D}$.
Soil varies smoothly across a field, so neighbouring plots resemble each other whatever their genotype.
These spatial trends are removed from each date's embeddings with a spatial mixed model over plot rows and columns~\cite{rodriguez-alvarezCorrectingSpatialHeterogeneity2018} (\cref{sec:suppl-settings}).
To align growth stages across seasons, time is indexed by \emph{developmental time} in photothermal degree days since sowing, cumulative warmth weighted by day length (\cref{sec:suppl-settings}).
Per environment and date, the date mean is subtracted to remove daily light and stage offsets, and plot embeddings are averaged in $K$ degree-day intervals and concatenated into $x \in \mathbb{R}^{KD}$.

Let $m_{ge} \in \mathbb{R}^{KD}$ denote the mean of $x$ across replicate plots of genotype $g$ in environment $e$.
Under a multi-environment mixed model~\cite{smithAnalysisCropCultivar2005},
\begin{equation}
  m_{ge} = \mu_e + G_g + (GE)_{ge} + \bar\varepsilon_{ge},
  \label{eq:model}
\end{equation}
where $\mu_e$ is the environment offset, $G_g$ is the repeatable genetic effect with covariance $\Sigma_G$, $(GE)_{ge}$ is the genotype-by-environment interaction, assumed independent across environments, with covariance $\Sigma_{GE}$, and $\bar\varepsilon_{ge}$ is plot noise with per-plot covariance $\Sigma_\varepsilon$.
In general terms, $G_g$, ${(GE)}_{ge}$ and $\bar\varepsilon_{ge}$ are the unit effect, the unit-by-condition effect and the replicate noise.
Only $G_g$ repeats across distinct environments $e \neq e'$, assuming no non-genetic confound tracks genotypes across environments.
Because dissecting ${(GE)}_{ge}$ requires large multi-site networks, the genetic directions, the GWAS and the cross-environment agreement loss treat it as noise (\cref{sec:discussion}).

\subsection{Genetic directions}
\label{sec:genetic-directions}

Across environment pairs $e \neq e'$ weighted by shared genotype count, symmetric cross-environment and total covariances are pooled over the genotypes each pair shares
\begin{equation}
  \begin{aligned}
    B &= \tfrac12 \bigl( \operatorname{Cov}(m_{ge}, m_{ge'})
    + \operatorname{Cov}(m_{ge'}, m_{ge}) \bigr), \\
    T &= \tfrac12 \bigl( \operatorname{Cov}(m_{ge})
    + \operatorname{Cov}(m_{ge'}) \bigr).
  \end{aligned}
  \label{eq:moments}
\end{equation}
Under \cref{eq:model}, $B$ estimates $\Sigma_G$, whereas $T$ estimates $\Sigma_G + \Sigma_{GE} + \Sigma_\varepsilon / n$ for effective replicate count $n$~\cite{smithAnalysisCropCultivar2005}.
Projecting onto $w \in \mathbb{R}^{KD}$ defines scores $w^\top m_{ge}$ with variances $\sigma^2_G = w^\top \Sigma_G w$, $\sigma^2_{GE} = w^\top \Sigma_{GE} w$ and $\sigma^2_\varepsilon = w^\top \Sigma_\varepsilon w$, giving cross-environment correlation
\begin{equation}
  \rho(w) = \frac{w^\top B w}{w^\top T w}
  \approx \frac{\sigma^2_G}{\sigma^2_G + \sigma^2_{GE} + \sigma^2_\varepsilon/n},
  \label{eq:rho}
\end{equation}
which, counting the interaction as noise, is the broad-sense heritability along $w$ of a genotype's mean in one environment.
Because $KD$ can exceed the genotype count, the \emph{genetic directions}, or $G$ directions, are fitted via the regularized generalized eigenproblem $B w = \mu\,(T + \gamma I)\,w$ of correlated components analysis~\cite{parraCorrelatedComponentsAnalysis2019}.
Unlike linear discriminant analysis across genotypes, whose scatter retains $\Sigma_{GE}$ and noise, $B$ pairs only distinct environments.
Subtracting $B$ from within-environment replicate covariance estimates $\Sigma_{GE}$, and solving the eigenproblem with this estimate in place of $B$ yields the \emph{genotype-by-environment interaction directions}, or $G{\times}E$ directions (\cref{sec:suppl-method}).

\begin{figure}[t]
  \centering
  \includegraphics[width=\columnwidth]{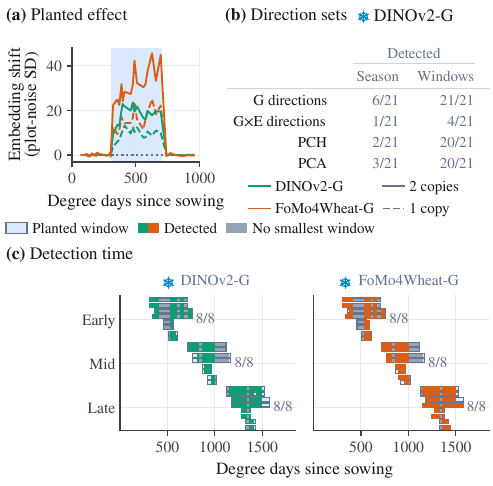}
  \caption{%
    \textbf{Windowed image-planting benchmark.}
    \textbf{(a)}~Shift of one plot's frame embeddings under a 400-degree-day green-channel planting at dosages 1 and 2 from dosage 0, along the edit's mean direction, in plot-noise standard deviations on frozen DINOv2-G and FoMo4Wheat-G.
    \textbf{(b)}~Planted effects detected on DINOv2-G with $G$ directions, $G{\times}E$ directions, PCH and PCA, over the draws all four share.
    The Season column counts detections in the whole-season window and the Windows column counts those in any window, both from one scan at its family-wise threshold over all 516 windows.
    \textbf{(c)}~Planted windows and the windows in which the scan detects each effect for all eight draws, with detected fractions at right.
    Grey marks planted spans that no window of the shortest tested length covers (\cref{sec:suppl-planted}).%
  }
  \label{fig:planted}
\end{figure}

Before the eigenproblem is solved, $x$ is whitened by its replicate-plot noise, so that the regularized solution does not depend on the scale or basis of an encoder's features (\cref{sec:suppl-method}).
The $k$ leading eigenvectors are scaled to unit variance under $T$, and an encoder is evaluated by $\sum_{j=1}^{k} \rho(w_j)$, bounded above by $k$, on held-out genotypes and environments.

\begin{figure*}[t]
  \centering
  \includegraphics[width=\textwidth]{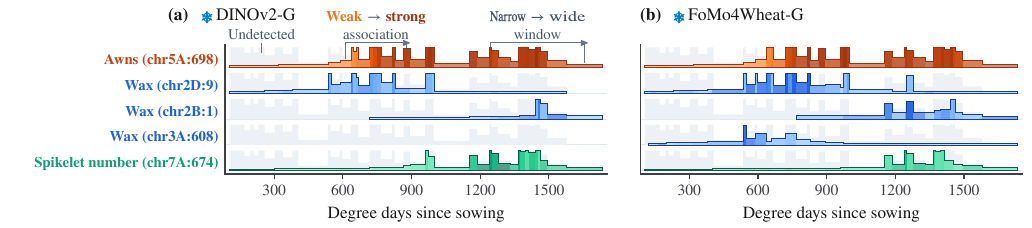}
  \caption{%
    \textbf{Seasonal windows of the five named loci on frozen DINOv2-G and FoMo4Wheat-G\@.}
    Retained developmental-time windows across the five named loci on \textbf{(a)}~frozen DINOv2-G and \textbf{(b)}~wheat-adapted FoMo4Wheat-G (\cref{sec:suppl-scan}).
    Narrower retained windows are drawn taller, and stronger associations are drawn darker on each locus's own colour scale, over the tested windows in grey.%
  }
  \label{fig:time}
\end{figure*}

\subsection{Genomic prediction and GWAS}
\label{sec:scan}

Because no marker enters the fit, the markers test the directions independently.
A \emph{marker} is a genome position with two variants, called \emph{alleles}.
Each genotype carries two copies of every chromosome, so its \emph{dosage}, the number of copies of one allele, is 0, 1 or 2.
For genomic prediction, a kinship linear mixed model~\cite{vanradenEfficientMethodsCompute2008} predicts each genotype's whole-season scores from all markers jointly, and its $R^2$ on held-out genotype folds is the \emph{genomic prediction $R^2$}.
For the GWAS, environment-centred scores averaged across environments give one $k$-dimensional phenotype per genotype, and a multivariate extension of kinship mixed-model association~\cite{kangVarianceComponentModel2010} tests all $k$ directions jointly at each marker.

Because whole-season directions can dilute an effect visible during part of the season, the eigenproblem is solved again on the same embeddings in nested windows of contiguous intervals, covering up to the full season, and the $k$ leading directions of each window are tested for several block sizes $k$.
Relatedness-preserving permutations~\cite{abneyPermutationTestingPresence2015} calibrate thresholds controlling family-wise false detections across all windows and widths jointly.
Each marker's \emph{scan strength} is its $-\log_{10} p$ divided by its block threshold, so detections exceed $1$.
A top-down search retests parent-window loci conditionally on one another, merges linked markers, and dates each locus by its shortest retaining windows (\cref{sec:suppl-scan}).
Loci are named by chromosome and position in megabases on the IWGSC RefSeq v1.0 genome~\cite{iwgscShiftingLimitsWheat2018}, as in chr7A:674.
Projecting date-centred patch tokens onto a locus's out-of-fold linear readout localizes its visual effect within plots (\cref{sec:suppl-wapo}).

\subsection{Planted effects}
\label{sec:planted}

With the causal loci unknown, a GWAS of real images cannot separate an encoder without signal from a test without power.
Synthetic effects are therefore planted in proportion to dosage at real markers far from detected loci, so that they follow the genotypes' relatedness (\cref{sec:suppl-settings}).
Plantings test the full pipeline by scaling the green channel or blurring whole frames of a genotype's plots within one season window (\cref{fig:planted}), and permuting genotypes measures false detections.

\subsection{Cross-environment agreement loss}
\label{sec:loss}

Each training step samples two environments at similar developmental times and takes random crops of $N$ genotypes grown in both.
Because each environment's crops share one date's weather and light, under \cref{eq:model} the features of a genotype in the two environments correlate across the $N$ genotypes only through genetic effects.
The \emph{cross-environment agreement loss} $\mathcal{L}_{\text{agree}}$ applies Barlow Twins~\cite{zbontarBarlowTwinsSelfSupervised2021} across conditions~\cite{haslumMetadataguidedConsistencyLearning2023} to these pairs, so that interaction and noise raise the loss much as they lower $\rho$ in \cref{eq:rho} (\cref{sec:suppl-agree}).
In \cref{sec:exp-ssl}, $\mathcal{L}_{\text{agree}}$ is added to the losses of the DINOv2 and LeJEPA recipes.
\section{Experiments}
\label{sec:experiments}

\subsection{Data, encoders and evaluation}
\label{sec:protocol}

\paragraph{Data.}
FIP~1.0~\cite{rothFIP10Data2025} provides top-down RGB image series of winter wheat plots in six seasons at one site, each season forming one environment with usually two randomized replicates per genotype.
Of 904 genotypes, 391 appear in at least two environments and are used to fit the $G$ directions, and the GWAS scans the 308 of them grown in 2016--2018 with public SNP marker data, at 18,701 markers with minor allele frequency of at least 5\% (\cref{sec:suppl-settings,sec:suppl-data}).

\paragraph{Encoders.}
The evaluation covers 34 frozen encoders from ten families (\cref{fig:scaling,sec:suppl-encoders}), namely DINOv2~\cite{oquabDINOv2LearningRobust2024}, DINOv3~\cite{simeoniDINOv32025}, LeJEPA~\cite{balestrieroLeJEPAProvableScalable2025}, MAE~\cite{heMaskedAutoencodersAre2022}, Web-MAE~\cite{fanScalingLanguageFreeVisual2025}, BioCLIP~2~\cite{guBioCLIP2Emergent2025}, MetaCLIP~2~\cite{chuangMetaCLIP22025} and SAM~3~\cite{carionSAM3Segment2026}, all trained on natural and web images, plus wheat-adapted FoMo4Wheat~\cite{hanFoMo4WheatReliableCrop2025} and multi-crop diffusion SPROUT~\cite{xiangSPROUTScalableDiffusion2026}.
Untrained encoders, genotype-permuted DINOv2-S and 50 colour and texture statistics serve as baselines.

\paragraph{Settings and metrics.}
The season is grouped into $K = 53$ intervals from 102 to 1,735 degree days, and the GWAS scans 516 nested windows, each one interval or a run of adjacent ones (\cref{sec:suppl-settings}).
In each window it tests directions fitted on all six environments, in blocks $k \in \{8, 16, 32\}$ against 100,000 relatedness-preserving permutations at joint family-wise error 0.05.
Agreement metrics refit directions without 2019 and the 30 test genotypes of the FIP~1.0 split, then report $\sum_{j=1}^{16}\rho(w_j)$ on those 30 unseen genotypes and between 2019 and non-2019 means of 74 shared genotypes.
Genomic prediction $R^2$ is the five-fold cross-validated $R^2$ with which markers predict the 16 whole-season genotype scores, pooled over directions.
Ridge-regression trait probes are fit on non-2019 training splits (\cref{sec:suppl-yield}).

\subsection{Validation of the \texorpdfstring{\boldmath$G$}{G} directions}
\label{sec:exp-directions}

\paragraph{Comparison with PCA and PCH.}
On held-out genotypes, genetic effects explain 12.99 of 16 variance units along the $G$ directions of frozen DINOv2-G, against 10.14 for PCA (\cref{fig:validation}a) and 3.14 for random directions (\cref{sec:suppl-pch}).
PCH~\cite{ottPrincipalComponentsApproachBased1999} splits its variance about evenly between genetic effects and interaction, because replicates within one environment confound $G_g$ with $(GE)_{ge}$, whereas the $G{\times}E$ directions hold interaction with almost no genetic variance (\cref{sec:suppl-pch}).
Withheld markers support the separation, as summed genomic prediction $R^2$ reaches 5.22 across folds and 3.22 on unseen genotypes for the $G$ directions, against 5.03 and 2.57 for PCA (\cref{fig:validation}b).
Across all 516 windows, the $G$ directions, PCA and PCH of DINOv2-G reach similar conditional scan strengths at B1 and on the mean of the wax-associated loci, but at chr7A:674 the $G$ directions reach 2.18 against 1.90 for PCA and 1.72 for PCH (\cref{fig:validation}c).
Ridge probes on the 16 $G$ directions predict heading, height, yield and protein on unseen genotypes with mean $R^2$ of 0.51 on DINOv2-G, against 0.45 on PCA and 0.33 from markers (\cref{fig:validation}d,e).

\begin{figure*}[t]
  \centering
  \includegraphics[width=\textwidth]{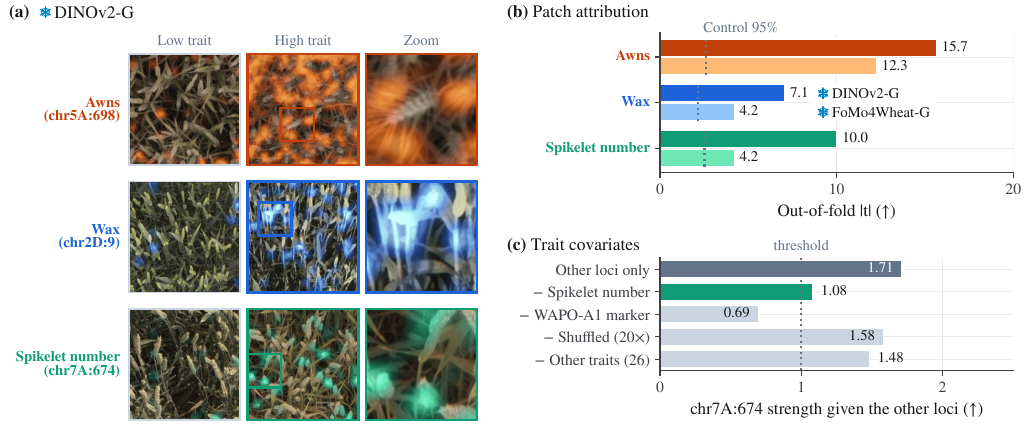}
  \caption{%
    \textbf{Patch attribution and trait covariates across detected loci.}
    \textbf{(a)}~Low- and high-trait plots with linear patch attribution of frozen DINOv2-G, zoomed at B1, chr2D:9 and chr7A:674 near WAPO-A1.
    \textbf{(b)}~Out-of-fold top-1\% $|t|$ on DINOv2-G and FoMo4Wheat-G against 95th-percentile controls (\cref{sec:suppl-wapo}).
    \textbf{(c)}~Whole-season chr7A:674 scan strength on DINOv2-G given the other detected loci, alone and with spikelet number~\cite{muqaddasiTaAPOA1OrthologRice2019}, an intragenic WAPO-A1 marker, the median of 20 within-dosage spikelet shuffles or 26 other traits as covariates.%
  }
  \label{fig:looks}
\end{figure*}

\paragraph{Recovery of planted effects.}
Green-channel and Gaussian-blur edits lasting 100 or 400 degree days were planted at three season positions, and the frames were encoded with frozen DINOv2-G and FoMo4Wheat-G (\cref{fig:planted}a).
On the seven draws scanned with all four DINOv2-G direction sets, the scan detects all 21 edits with $G$ directions, 20 each with PCH and PCA and 4 with $G{\times}E$ directions (\cref{fig:planted}b).
The whole-season window alone detects 6 of these edits with $G$ directions, 3 with PCA, 2 with PCH and 1 with $G{\times}E$ directions, each lasting 400 degree days, so shorter windows cut the lead of $G$ directions to one edit (\cref{sec:suppl-planted}).
On all eight draws, both encoders detect all 24 edits at their planted times (\cref{fig:planted}c), and 2 of the 120 null scans across both encoders and the four direction sets make a false detection, fewer than the 6 expected (\cref{sec:suppl-planted}).

\subsection{Benchmark of frozen encoders}
\label{sec:exp-loci}

\paragraph{Agreement and genomic prediction.}
Every pretrained encoder exceeds untrained DINOv2-S and colour and texture statistics in agreement on both splits, and permuting genotypes leaves almost no agreement (\cref{fig:scaling}a,b and \cref{sec:suppl-encoders}).
Held-out agreement orders encoder families consistently with genomic prediction $R^2$, and DINOv3-7B reaches the highest agreement on both splits and ties FoMo4Wheat-G for the highest $R^2$ (\cref{fig:scaling}a--c). %
Wheat-adapted FoMo4Wheat and taxonomic BioCLIP~2 come closest to DINOv2 and DINOv3, and the other six families stay below DINOv3-S on unseen genotypes at every size tested.
In 2019, DINOv2 and DINOv3 gain modestly with size, whereas FoMo4Wheat differs from size-matched DINOv2 by amounts whose bootstrap intervals span zero, despite FIP~1.0 images in its pretraining~\cite{hanFoMo4WheatReliableCrop2025} (\cref{sec:suppl-encoders}). %

\paragraph{Detected loci.}
Frozen DINOv2-G and FoMo4Wheat-G, which continues DINOv2 pretraining on wheat images at the same Giant size, each detect nine loci across the 516 windows, and the 34 frozen backbones detect 6 to 12 (\cref{sec:suppl-scan,sec:suppl-encoders}).
The strongest lies on chromosome 5A at the B1 locus, where a gene suppresses awns, the bristles of the ear~\cite{huangDominantInhibitionAwn2020,dewittSequencebasedMappingIdentifies2020}.
The loci chr3A:608 and chr2B:1 lie at two published major leaf-wax regions~\cite{wurschumRefiningGeneticArchitecture2020}, chr2D:9 lies 6~megabases from a putative one, and on frozen DINOv2-S leaf-wax scores as a covariate lower the chr2B:1 and chr2D:9 scan strengths below all shuffled controls (\cref{sec:suppl-wapo}).
On the mean of these three wax-associated loci, colour and texture statistics exceed 22 of the 28 web-pretrained encoders but only one of the six crop-pretrained ones (\cref{fig:scaling}e).
In its own scan, every frozen backbone except SPROUT-B, 33 of 34 across all ten families, detects chr7A:674 near WAPO-A1, a gene for the number of spikelets per ear~\cite{kuzayWAPOA1CausalGene2022}, which the phenotyping platform never measures and FIP~1.0 does not record.
To test whether this association reflects spikelet number, we scan frozen DINOv2-G over the whole season given the other detected loci on the 281 genotypes that have published spikelet number from independent trials and an intragenic WAPO-A1 marker~\cite{muqaddasiTaAPOA1OrthologRice2019}.
Spikelet number as a covariate lowers the 7A scan strength from 1.71 to 1.08, just above the threshold but below all 20 controls that shuffle spikelet number within 7A dosage groups, and the intragenic marker lowers it to 0.69 (\cref{fig:looks}c).
Patch projections of DINOv2-G localize awns at B1, culm and sheath wax at chr2D:9 and ears at chr7A:674 (\cref{fig:looks}a,b).
DINOv2 captures 7A more strongly than FoMo4Wheat at each shared size but the mean of the wax-associated loci more weakly at Base and Giant, and DINOv2-G misses chr3A:608, which FoMo4Wheat-G detects (\cref{fig:scaling,fig:time}).

\begin{figure*}[t]
  \centering
  \includegraphics[width=\textwidth]{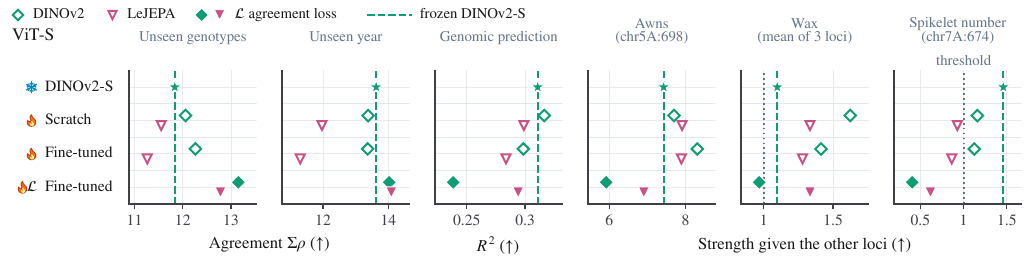}
  \caption{%
    \textbf{ViT-S trained on field images against frozen DINOv2-S\@.}
    The six measures of \cref{fig:scaling} for ViT-S after 220,000 steps under DINOv2 and LeJEPA, trained from scratch, fine-tuned from DINOv2-S, or fine-tuned with Barlow Twins $\mathcal{L}_{\text{agree}}$, against frozen DINOv2-S as a dashed line (\cref{sec:suppl-sizes,sec:suppl-agree}).%
  }
  \label{fig:ssl}
\end{figure*}

\subsection{Seasonal timing of loci}
\label{sec:exp-time}

Frozen DINOv2-G and FoMo4Wheat-G together detect 11 loci, seven of them shared, and the nested windows place each in the season relative to heading, the median ear emergence at 788 photothermal degree days (\cref{fig:time} and \cref{sec:suppl-scan}).
In vegetative growth the encoders detect chr5A:522, chr3A:654 and chr5B:694, and during stem elongation and heading chr2D:9, chr5A:573 and chr3A:608.
B1 at chr5A:698 is detected next, from before heading through ear maturation, chr7B:47 across heading, and chr7A:674, chr2B:19 and chr2B:1 after heading.

\subsection{In-domain self-supervised training}
\label{sec:exp-ssl}

Field training uses less diverse images and less compute than web pretraining.
The views of each training image also show one plot on one date, so they share that plot's environment as well as its genotype.
ViT-S~\cite{dosovitskiyImageWorth16x162021} is trained from scratch and DINOv2-S is fine-tuned, each for 220,000 steps with the DINOv2 and LeJEPA recipes (\cref{fig:ssl} and \cref{sec:suppl-sizes}).
All four encoders exceed frozen DINOv2-S on the mean of the wax-associated loci, and ViT-S trained from scratch with the DINOv2 recipe exceeds every frozen encoder on it.
At 7A, by contrast, all four fall below frozen DINOv2-S, and only the two trained with the DINOv2 recipe pass the threshold.
These gains at the wax loci do not extend to agreement or genomic prediction $R^2$, where none of the four clearly exceeds frozen DINOv2-S and the two trained with LeJEPA fall well below it in 2019 agreement.

\paragraph{Fine-tuning with the cross-environment agreement loss.}
\label{sec:exp-loss}
Adding $\mathcal{L}_{\text{agree}}$ on genotypes paired across environments at most 50 degree days apart raises the agreement of fine-tuned DINOv2-S on unseen genotypes by 0.89 under the DINOv2 recipe and by 1.52 under LeJEPA, lifting both encoders above frozen DINOv2-S, and it raises their 2019 agreement too (\cref{sec:suppl-agree}).
Under both recipes, however, the loss lowers scan strength at B1 and 7A, and neither encoder trained with it exceeds frozen DINOv2-S in genomic prediction $R^2$\@.
Agreement can thus rise while scan strength falls, so encoders trained to raise agreement must be checked against markers.
\section{Discussion}
\label{sec:discussion}

\paragraph{Use in breeding trials.}
Multi-environment replication turns frozen foundation encoders into label-free phenotyping and evaluation tools that retain heritable associations, which in-domain training shifts from 7A towards the wax-associated loci.
Breeding programmes can score trial archives with off-the-shelf backbones, rank encoders by held-out agreement without trait labels, and include genotypes without markers.
Because GWAS tests markers one at a time, it detects single loci of large effect rather than polygenic traits of many small effects.
At breeding scale, polygenic traits such as yield need phenomic prediction from $G$-direction scores or genomic prediction from markers~\cite{melsenImprovingGenomicPrediction2025,kunstLatentFactorApproach2026a}.
In most probed models, 32 $G$ directions beat 16 on same-season yield and protein, the FIP~1.0 benchmark targets~\cite{chenComparativeAnalysisImageBased2025}, but lose on 2019 yield without 2019 images, so probes alone do not rank encoders (\cref{sec:suppl-yield}).

\paragraph{Beyond plants.}
Cross-condition subspaces could apply wherever studies image the same unit in replicates under changing conditions, as in repeat-visit retinal or cardiac cohorts, multi-year satellite series~\cite{manasSeasonalContrastUnsupervised2021,ayushGeographyAwareSelfSupervisedLearning2021} and Cell Painting batches~\cite{haslumMetadataguidedConsistencyLearning2023,huangEfficientCellPainting2025}, although this study tests wheat trials only.

\paragraph{Genotype-by-environment interaction.}
We treat the interaction $(GE)_{ge}$ as noise to isolate stable genetics, setting aside genotype-specific responses to the environment~\cite{kronenbergTemperatureResponseWheat2021}.
Scanning inter-year contrasts along $G{\times}E$ directions on frozen DINOv2-S detects only three loci, so dissecting the interaction needs large multi-site networks~\cite{smithAnalysisCropCultivar2005}.

\paragraph{Limitations.}
This study covers one crop, site and platform across six seasons, so $G_g$ also includes any adaptation of a genotype to this site that repeats across seasons.
In the top-down search on DINOv2-S, detections beyond B1 reach a scan strength of at most 1.36 (\cref{sec:suppl-scan}), and the permutation thresholds do not control the error rate of the conditional retests, so small differences in locus counts do not rank encoders.
A non-genetic effect that followed genotypes across seasons would raise agreement as genetic effects do, but it would raise scan strength at a marker only if it also followed the marker's dosage.
The scans rediscover published loci at B1, the leaf-wax regions and near WAPO-A1 at matching growth stages and organs, so the directions carry genetic effects.
Plot resolution still prevents counting spikelets directly.
\section*{Use of Generative AI}
Claude Opus~5.5 and Gemini Carbon were used through Claude Code and Antigravity in all aspects of this work, including ideation, coding, running and analysing experiments, writing figure-plotting and layout code, and drafting and reviewing the text.
The authors reviewed all content and take full responsibility for it.

\maketitlesupplementary%
\setcounter{section}{0}
\renewcommand{\thesection}{S\arabic{section}}
\renewcommand{\theHsection}{S\arabic{section}}
\setcounter{equation}{0}
\renewcommand{\theequation}{S\arabic{equation}}
\renewcommand{\theHequation}{S\arabic{equation}}
\setcounter{table}{0}
\renewcommand{\thetable}{S\arabic{table}}
\renewcommand{\theHtable}{S\arabic{table}}
\setcounter{figure}{0}
\renewcommand{\thefigure}{S\arabic{figure}}
\renewcommand{\theHfigure}{S\arabic{figure}}

\Cref{tab:suppl-map} lists the contents of each supplementary section and the main-paper sections it supports, and \cref{tab:suppl-terms} defines the terms that the paper and the supplement use.

\begin{table}[ht]
  \centering
  \footnotesize
  \setlength{\tabcolsep}{3.0pt}
  \begin{tabular}{@{}l >{\raggedright\arraybackslash}p{0.56\columnwidth} l@{}}
    \toprule
    & Contents & For \\
    \midrule
    \mbox{\ref{sec:suppl-settings}} & Field correction, developmental time, intervals and windows, genotype sets, settings & \S\ref{sec:setting}, \S\ref{sec:planted}, \S\ref{sec:protocol} \\
    \mbox{\ref{sec:suppl-method}} & Derivation of the $G$ and $G{\times}E$ directions, noise whitening & \S\ref{sec:genetic-directions}, \S\ref{sec:discussion} \\
    \mbox{\ref{sec:suppl-scan}} & GWAS over windows, scan strengths, detected loci & \S\ref{sec:scan}, \S\ref{sec:exp-loci}, \S\ref{sec:exp-time}, \S\ref{sec:discussion} \\
    \mbox{\ref{sec:suppl-data}} & Images, splits and markers & \S\ref{sec:protocol} \\
    \mbox{\ref{sec:suppl-encoders}} & All frozen encoders and baselines & \S\ref{sec:protocol}, \S\ref{sec:exp-loci} \\
    \mbox{\ref{sec:suppl-sizes}} & Training recipes and length & \S\ref{sec:exp-ssl} \\
    \mbox{\ref{sec:suppl-planted}} & Planted effects and null scans & \S\ref{sec:exp-directions} \\
    \mbox{\ref{sec:suppl-pch}} & $G$ directions against PCA and PCH & \S\ref{sec:genetic-directions}, \S\ref{sec:exp-directions} \\
    \mbox{\ref{sec:suppl-wapo}} & Patch projections, reference traits, 7A locus & \S\ref{sec:scan}, \S\ref{sec:exp-loci} \\
    \mbox{\ref{sec:suppl-agree}} & Cross-environment agreement loss & \S\ref{sec:loss}, \S\ref{sec:exp-ssl} \\
    \mbox{\ref{sec:suppl-yield}} & Probes of yield and protein & \S\ref{sec:protocol}, \S\ref{sec:exp-directions}, \S\ref{sec:discussion} \\
    \bottomrule
  \end{tabular}
  \caption{%
    \textbf{Sections of the supplement.}%
  }
  \label{tab:suppl-map}
\end{table}

\begin{table}[ht]
  \centering
  \scriptsize
  \setlength{\tabcolsep}{3.0pt}
  \begin{tabular}{@{}l >{\raggedright\arraybackslash}p{0.67\columnwidth}@{}}
    \toprule
    Term & Meaning \\
    \midrule
    \multicolumn{2}{@{}l}{\emph{Design}} \\
    Genotype $g$ & A plant variety, the unit of the design \\
    Environment $e$ & A season or site \\
    Plot & A replicate of a genotype in an environment \\
    Cell & A genotype in an environment, with cell mean $m_{ge}$ over its replicate plots \\
    Lot & Part of an environment's field that holds one randomized replicate of the genotypes \\
    \addlinespace[2pt]
    \multicolumn{2}{@{}l}{\emph{Time}} \\
    Developmental time & Photothermal degree days since sowing \\
    Interval & A span of developmental time in which plot embeddings are averaged \\
    Window & An interval or a run of non-overlapping intervals \\
    \addlinespace[2pt]
    \multicolumn{2}{@{}l}{\emph{Directions}} \\
    $G$ directions & Leading eigenvectors of correlated components analysis (\S\ref{sec:genetic-directions}), the genetic directions along which genotypes correlate across environments \\
    $G{\times}E$ directions & Genotype-by-environment interaction directions, fitted with the estimate of $\Sigma_{GE}$ in place of $B$ \\
    PCA & Leading principal components of each genotype's whitened mean over its environments \\
    PCH & Principal components of heritability, fitted across lots within each environment \\
    Block & The $k$ leading directions of a window, tested together \\
    Agreement & Sum of $\rho(w_j)$ over the $k$ leading directions on held-out genotypes or environments, at most $k$ \\
    \addlinespace[2pt]
    \multicolumn{2}{@{}l}{\emph{Markers and loci}} \\
    Marker & A genome position with two alleles \\
    Dosage & Number of copies of one allele on a genotype's two copies of the chromosome, 0, 1 or 2 \\
    Lead marker & The marker with the highest scan strength in a locus \\
    Locus & A genomic region where markers associate with the directions, named as in chr7A:674 \\
    Scan strength & A marker's $-\log_{10} p$ divided by its permutation threshold, so that a detected locus exceeds 1 \\
    \quad stepwise & Strength in the window where the search detects the locus, given the loci already detected there \\
    \quad whole-season & Strength in one scan over the whole season, given the lead markers of all other detected loci \\
    \quad pooled-conditional & Highest strength over all windows, given the other pooled loci active in each window \\
    Genomic prediction $R^2$ & Cross-validated $R^2$ with which markers predict the whole-season genotype scores \\
    \addlinespace[2pt]
    \multicolumn{2}{@{}l}{\emph{Encoders}} \\
    Frozen & Public pretrained weights, used without further training \\
    Untrained & Random weights, without any training \\
    From scratch & Trained on the field images from random weights \\
    \bottomrule
  \end{tabular}
  \caption{%
    \textbf{Terms of the paper and the supplement.}
    \Cref{sec:suppl-scan} describes the three scan strengths in full.%
  }
  \label{tab:suppl-terms}
\end{table}

\section{Settings}
\label{sec:suppl-settings}

\paragraph{Field correction.}
On each imaging date, the field correction fits every coordinate of the plot embeddings with a spatial mixed model~\cite{rodriguez-alvarezCorrectingSpatialHeterogeneity2018} that has genotype and lot as fixed effects, random row and column effects and a smooth surface over each lot.
The corrected value subtracts the lot, surface, row and column terms and keeps the genotype effect and the plot residual.
Each coordinate has its own variance components, so the correction depends on the axes of the embedding.
The difference between two plots of the same genotype on the same date contains field trend and plot noise without any genetic effect.
In each environment, the embeddings are therefore rotated to the principal axes of these date-centred differences, corrected along each axis and rotated back.
\Cref{sec:suppl-pch} repeats the held-out variance split without the correction (\cref{fig:suppl-field}).

\paragraph{Developmental time.}
Developmental time starts at zero at noon on each season's sowing day and adds $\operatorname{WE}(\tau)\, F(P) / 24$ photothermal degree days per hour.
Here $\tau$ is the hourly air temperature in the FIP~1.0 weather records, and $P$ is the day length in hours from civil dawn to civil dusk at the site.
The Wang-Engel temperature response $\operatorname{WE}$~\cite{wangSimulationPhenologicalDevelopment1998} is zero at 0 and 40 degrees Celsius and reaches its maximum at 27.7 degrees Celsius~\cite{wangUncertaintyCropYield2017}, where a full day at a photoperiod factor of 1 adds 27.7 degree days.
The photoperiod factor $F$ is that of the APSIM wheat model~\cite{holzworthAPSIMEvolutionNew2014,zhengAPSIMWheatModule2015} with its default parameters.

\paragraph{Intervals and windows.}
An interval is the shortest span between imaging dates in which at least three quarters of the genotypes that have marker data and grow in several environments have all of their plots imaged in at least two environments.
This rule yields 51 intervals and one boundary interval at each end of the season, 53 in all.
A plot without an image in an interval is set to zero there, which is the date-centred mean of its environment.
Runs grown by adding nearest non-overlapping intervals are processed from the fewest images upward, and each is kept alongside the 51 intervals unless the images it shares with a kept window reach 95\% of the geometric mean of their two image counts.
Every run starting at the first interval or ending at the last is added again with the boundary interval before it, after it or both, which gives 516 windows in all, including the whole season from 102 to 1,735 degree days.
In the scan, a window of several intervals uses every image between its first and last imaging date, so it also includes the images that fall between the 51 intervals.

\paragraph{Genotype sets.}
FIP~1.0 contains 904 genotypes, of which 391 are grown in at least two environments and provide the cells, each one genotype in one environment, used to fit the $G$ directions (\cref{sec:suppl-method}).
The GWAS scans the 308 genotypes of the fit that have marker data and a plot in 2016--2018, the seasons in which FIP~1.0 grows almost all genotypes of the GABI-WHEAT project (\cref{sec:suppl-data}).

\paragraph{Direction fit and genomic prediction.}
In 2019, 2021 and 2022 some genotypes of the GABI-WHEAT project share environments with other genotypes, so any difference between the means of these two cohorts is not a property of an individual genotype.
Fits of the directions and trait probes therefore centre cell means and plot traits within each environment and cohort, whereas held-out cells in cross-environment splits are centred within each environment only.
The ridge $\gamma$ equals the mean eigenvalue of $T$ over the span of the cells, so that it follows the scale of the whitened features and is not diluted by the directions outside that span.
Every analysis that splits genotypes into folds uses the same five folds.
Genomic prediction $R^2$ uses the 309 genotypes of the fit that have marker data, with their whole-season scores on the 16 leading directions estimated as best linear unbiased predictions.
Multi-target genomic best linear unbiased prediction predicts these scores from markers, fitted on four of the five folds and evaluated on the fifth.
The pooled $R^2$ is one minus the ratio of the residual to the total sum of squares, both summed over the 16 directions, so directions with more variance count more.
\Cref{fig:scaling}c and \cref{tab:suppl-frozen,tab:suppl-ssl,tab:suppl-agree} report this pooled $R^2$, and \cref{fig:validation}b reports the summed $R^2$ of \cref{sec:suppl-pch}.

\paragraph{Image tiling and brightness gain.}
The frame embedding averages the embeddings of six non-overlapping tiles of 320 pixels, each resized to the input size of the encoder (\cref{sec:suppl-encoders}).
Before encoding, all frames of a date are multiplied by a single gain that brings their mean brightness to that of the training split.

\paragraph{Planted effects.}
For dosage $c \in \{0, 1, 2\}$, the green-channel edit multiplies the green channel of an image $I$ by $1 + 0.04\, c/2$, and the blur edit forms $I + \tfrac{c}{2} \bigl(\operatorname{blur}_\sigma(I) - I\bigr)$ with a Gaussian blur of $\sigma = 0.75$ pixels.
Planted markers have a minor allele frequency of at least 25\% and lie at least 30 megabases from every detected locus.

\section{\texorpdfstring{\boldmath$G$ and $G{\times}E$}{G and G\texttimes{}E} directions}
\label{sec:suppl-method}

\paragraph{Cross-environment correlation under the mixed model.}
The effective replicate count $n$ in \cref{eq:rho} is the harmonic mean of the plot counts of the cells, with each cell counted once for every environment pair in which it appears.
The approximation in \cref{eq:rho} neglects the centring on each pair's shared genotypes and treats the ratio of the two estimates as the ratio of their expectations.
It also assumes an interaction that is independent across environments, whereas an interaction shared by the environments of 2016--2018, or by those of 2021--2022, repeats between them and enters $B$ alongside $\Sigma_G$.
Agreement on held-out genotypes and environments evaluates $\rho$ of \cref{eq:rho} along each fitted direction, without the ridge.

\paragraph{Noise whitening and basis invariance.}
Plot noise is estimated in each interval from the deviations of replicate plots from their cell mean, pooled over all cells with at least two imaged plots.
Averaging these covariances over the intervals of a window gives $\hat\Sigma_\varepsilon$, and a map $W$ with $W^\top \hat\Sigma_\varepsilon W = I$ whitens the features of every interval.
Each interval is then rescaled so that its own whitened plot noise has unit variance on average, which gives less weight to an interval with fewer images and noisier averages per plot.
An invertible linear map $A$ of the field-corrected features, such as a rescaling or mixing of their coordinates, only rotates the whitened features, by the same orthogonal matrix in every interval.
Such a rotation leaves $\gamma$, the eigenvalues and the scores unchanged.
Without the whitening, $\gamma I$ would stay fixed while $B$ and $T$ change with $A$, so the directions of an encoder and its agreement would depend on the scale and basis of its features.

\paragraph{Genotypes without marker data.}
Fitting the directions on all 391 genotypes instead of the 308 scanned ones raises the cross-environment correlation of the 16 leading directions on held-out genotypes with marker data in all 53 intervals, across five folds of genotypes.
On frozen DINOv2-S, the scan of the larger fit detects all nine loci of the smaller fit and three more, namely the wax-associated locus chr3A:608~\cite{wurschumRefiningGeneticArchitecture2020}, chr5A:677 and one marker without a chromosome position.

\paragraph{\boldmath$G{\times}E$ directions.}
Within an environment, the covariance between the means of a genotype in its two lots estimates $\Sigma_G + \Sigma_{GE}$, and subtracting the cross-environment covariance of the same genotypes leaves the estimate of $\Sigma_{GE}$ that replaces $B$ in the eigenproblem of \cref{sec:genetic-directions}.
For each pair of environments and each pair of intervals, both covariances are averaged over the genotypes that have images in both intervals in all four lots of the two environments.
Because a plot without an image is set to zero, a genotype with images in only one of the two environments would lower the cross-environment covariance and attribute part of $\Sigma_G$ to interaction.
The held-out variance components of \cref{fig:validation}a and \cref{tab:directions} likewise evaluate each genotype in an environment pair only on the intervals where it has images in all four lots.

\paragraph{Interaction between seasons.}
Inter-year contrasts within 2016--2018 cancel $G_g$, and the scan of \cref{sec:discussion} tests them along the $G{\times}E$ directions of each window.
On frozen DINOv2-S this scan detects three loci, the B1 locus chr5A:698~\cite{huangDominantInhibitionAwn2020,dewittSequencebasedMappingIdentifies2020} at a stepwise strength of 3.96 and two others at 1.07 and 1.10.

\section{The scan over windows}
\label{sec:suppl-scan}

\begin{figure*}[ht]
  \centering
  \includegraphics[width=\textwidth]{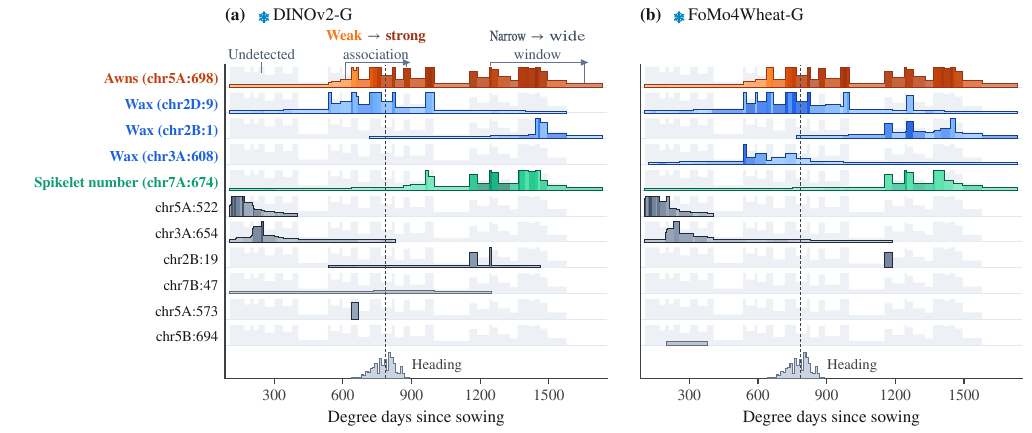}
  \caption{%
    \textbf{Retaining windows of the 11 loci detected by frozen DINOv2-G and FoMo4Wheat-G\@.}
    The figure extends \cref{fig:time} by the six other loci and by heading, on \textbf{(a)}~frozen DINOv2-G and \textbf{(b)}~FoMo4Wheat-G\@.
    Narrower retaining windows are drawn taller, and stronger associations are drawn darker on each locus's own colour scale, over the tested windows in grey.
    The histogram under the lanes counts the plots of the genotypes with marker data by their heading, and the dashed line marks the median at 788 degree days.%
  }
  \label{fig:suppl-seasons}
\end{figure*}

\paragraph{Mixed model and kinship.}
The $k$ leading directions of each window (\cref{sec:suppl-settings}) form a block $Y \in \mathbb{R}^{308 \times k}$ for the scanned genotypes, where each genotype row averages the scores of its environment-centred cell means across environments and each column is scaled to unit variance.
The 8- and 16-direction blocks are the leading columns of the 32-direction block, all taken from a single fit per window.
The kinship matrix $K$ is the genomic relationship matrix~\cite{vanradenEfficientMethodsCompute2008} of the scanned genotypes over all markers with a minor allele frequency of at least 5\%.
The multivariate mixed model~\cite{zhouEfficientMultivariateLinear2014} is $Y = \mathbf{1} \mu^\top + C \beta^\top + U + E$, with intercepts $\mu$ and covariate effects $\beta$.
The genetic effects $U$ have $\operatorname{vec}(U) \sim \mathcal{N}(0, V_g \otimes K)$, and the rows of the residuals $E$ are independent with covariance $V_e$.
The covariate matrix $C$ contains the dosages of the lead markers for all loci already retained in that window.
Restricted maximum likelihood fits $V_g$ and $V_e$ once per block without the tested marker, and every marker is then tested as a further column of $C$ with these variance components fixed~\cite{kangVarianceComponentModel2010}.
Markers linked to the loci in $C$ are excluded from the kinship matrix and from testing.

\paragraph{Joint test of a block.}
The joint test is a Wald test of this multivariate mixed model at the fixed variance components.
In the canonical directions that diagonalize $V_g$ and $V_e$ jointly, it sums the squares that the marker explains and divides by a single residual variance pooled over the $k$ directions.
Any other $k$ directions that span the same subspace of the window give the same statistic, so a detection does not depend on the individual directions that the eigenproblem returns.
The statistic is converted to $-\log_{10} p$ by a $\chi^2$ law with $k$ degrees of freedom, which holds only approximately when the marker has no effect.
The approximation does not affect detections, since the permutation threshold passes through the same conversion.

\paragraph{Permutations and the threshold of each block.}
The threshold of each block comes from permutations that preserve the relatedness among genotypes~\cite{abneyPermutationTestingPresence2015}.
With the variance components of the block held fixed, the residuals of each canonical direction are whitened by their model covariance, permuted across genotypes in one order shared by all directions, and mapped back.
The same 100,000 permutations are applied to all 1,548 blocks, and each permutation records the largest statistic of every block over all markers.
In each permutation, every block receives a $p$ value, which is the rank of its maximum from the top among the block's own null maxima, divided by the number of permutations plus one.
The 5\% quantile over permutations of the smallest of these $p$ values is the level $\alpha$ shared by all blocks, and the threshold of a block is the $1 - \alpha$ quantile of its own null maxima.
When no marker has an effect, at least one block in any window then crosses its threshold with probability 0.05, however strongly the blocks correlate.
When the search tests a window given the loci it already retains, the null maxima are recomputed under that model with the same permutations, and each block keeps its level $\alpha$.
Because the search chooses these loci from the same data, this level does not control the error rate of the conditional retests (\cref{sec:discussion}).

\paragraph{Top-down search.}
The search proceeds from the whole season to successively shorter windows, and each window starts from the union of the loci retained by the shortest windows that contain it.
Taking the highest scan strength across the window's three blocks, the search iteratively drops the weakest retained locus at or below 1, retesting the remaining loci with one another as covariates until all exceed 1.
It then iteratively adds the strongest remaining passing marker as a covariate, up to ten new loci per window, prunes once more in the same way, and passes the loci that remain to the windows it contains.

\paragraph{Linked markers.}
Markers within 10 megabases of a detected marker belong to its locus when their dosages correlate with its dosages at $r^2 > 0.2$ among the 308 scanned genotypes.
Markers anywhere on the genome with $r^2 \ge 0.75$ belong to it too, which merges homoeologous or unplaced duplicates.
A later detection whose marker lies in an existing locus belongs to that locus and adds its own linked markers to it, so a locus detected in several windows counts once.

\paragraph{Three scan strengths.}
The stepwise strength of a locus is its strength in the window where the search detects it, given the loci already detected in that window and measured against the family-wise threshold over all windows and widths.
When the search detects a locus in several windows, its stepwise strength is the highest of them.
The detections of the search and the locus counts of every scan over windows are based on the stepwise strength.
The whole-season strength comes from a single scan of $k$ directions over the whole season, with the lead markers of all other detected loci as covariates and that scan's own 0.05 permutation threshold.
It gives the locus counts of \cref{tab:directions} at 8, 16 and 32 directions and, at 16 directions, the 7A tests of \cref{fig:looks}c and \cref{sec:suppl-wapo}.
The pooled-conditional strength tests every encoder and direction set on the same loci with the same covariates.
Merging the detections of all frozen encoders and of the colour and texture statistics wherever their lead markers are linked gives 17 pooled loci.
A pooled locus is active in every window where at least two of these scans retain it, or where the only scan that detects it retains it, and in the window of its strongest detection.
Each window tests a pooled locus given all other pooled loci active in that window, and the pooled-conditional strength is the highest strength over all 516 windows.
It is reported in \cref{fig:scaling}d--f, \cref{fig:validation}c, \cref{fig:ssl} and \cref{tab:suppl-frozen,tab:suppl-ssl}. %

\paragraph{Detected loci.}
Following region-based sequential testing~\cite{meijerRegionbasedMultipleTesting2015}, each detected locus is summarized by its shortest retaining windows, defined as those that retain it and contain no shorter retaining window.
\Cref{fig:suppl-seasons} shows the retaining windows of the 11 loci detected by frozen DINOv2-G and FoMo4Wheat-G and marks heading, relative to which \cref{sec:exp-time} places each locus in the season.
Frozen DINOv2-S detects 12 loci, of which the B1 locus chr5A:698 is the strongest at a stepwise strength of 7.32 and chr7A:674 the second strongest at 1.36.

\section{Data, splits and markers}
\label{sec:suppl-data}

\paragraph{Seasons, plots and frames.}
FIP~1.0~\cite{rothFIP10Data2025} images winter wheat trials at one site in the six seasons 2016--2019, 2021 and 2022, with 4,058 plots of 904 genotypes in total.
Each frame is a 960 by 640 pixel image of the seven inner sowing rows of a plot.
In 2019 two experiments share the field, the lots and the sowing and harvest dates, and they are treated as one environment.

\paragraph{Season-end cut-outs.}
FIP~1.0 cuts each frame out of a raw photograph by aligning the photograph to the soil of the plot, which fails once the canopy covers the soil.
For the 4,467 photographs of 2017 and 2019 taken after a plot's last aligned photograph, the frame is cut with the rectangle of the plot's nearest aligned photograph, shifted by the change in camera position between the two dates.

\begin{figure*}[t]
  \centering
  \includegraphics[width=\textwidth]{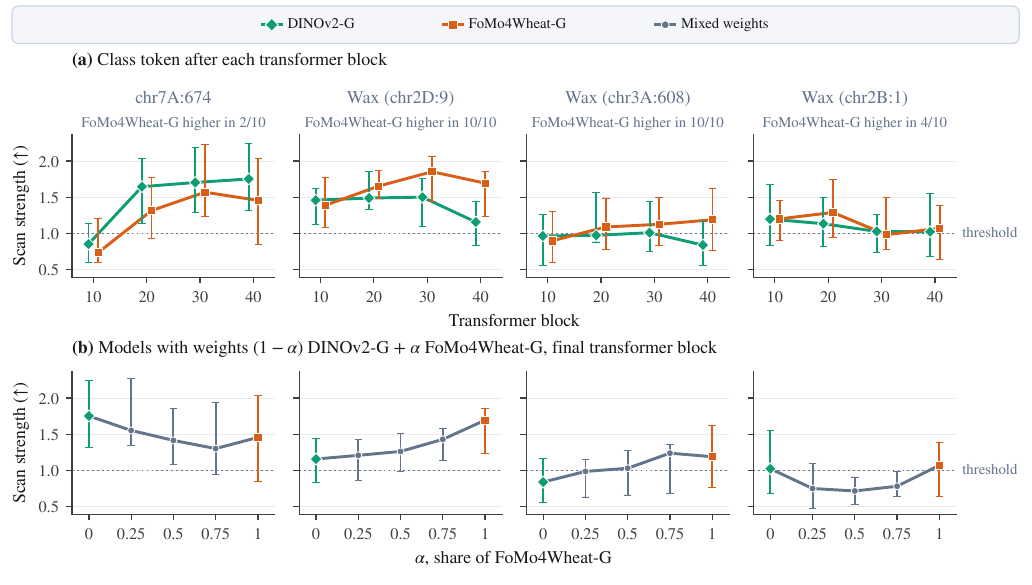}
  \caption{%
    \textbf{Scan strengths of frozen DINOv2-G and FoMo4Wheat-G at chr7A:674 and the three wax-associated loci across ten genotype draws.}
    \textbf{(a)}~Strength in the reduced scan of \cref{sec:suppl-encoders} on the class token after transformer blocks 10, 20, 30 and 40 of frozen DINOv2-G and FoMo4Wheat-G, where block 40 gives the output of the encoder.
    \textbf{(b)}~Strength at the output of encoders whose weights are $1 - \alpha$ times those of DINOv2-G plus $\alpha$ times those of FoMo4Wheat-G\@.
    Points are medians over the ten draws, and bars run from the lowest to the highest strength among them.
    The number under each locus name gives the draws in which FoMo4Wheat-G exceeds DINOv2-G at the output of the encoder.
    The dotted line marks a strength of 1.%
  }
  \label{fig:suppl-giants}
\end{figure*}

\paragraph{Splits.}
FIP~1.0 holds out the plots of 2019 and of 30 unseen genotypes, and divides the other plots into training, validation and test plots.
Agreement in 2019 compares 74 genotypes, which are the 30 unseen ones and 44 other genotypes of 2019 that also grow in another season (\cref{sec:protocol}).

\paragraph{Markers.}
Marker data come from the GABI-WHEAT project~\cite{gognaGabiWheatPanel2022}, which genotyped 372 genotypes with a 90k marker array, of which 312 grow in FIP~1.0.
FIP~1.0~\cite{rothFIP10Data2025} filters and imputes these markers and provides 18,845 of them.
The chromosome of each marker is checked against all alignments of the marker's array probe to the IWGSC RefSeq v1.0 reference~\cite{iwgscShiftingLimitsWheat2018}, against the marker's linkage disequilibrium with other markers and against published genetic maps, which leaves 121 markers unplaced.
The missing calls are then imputed again within the corrected chromosomes.
The scan keeps the 18,701 markers whose minor allele frequency among the 308 scanned genotypes is at least 5\%.

\section{All frozen encoders and baselines}
\label{sec:suppl-encoders}

\Cref{tab:suppl-frozen} reports agreement, genomic prediction $R^2$, detected loci and scan strengths for the 34 frozen encoders across ten families, alongside untrained DINOv2-S, genotype-permuted DINOv2-S and the colour and texture statistics.
In its own scan, every frozen encoder except SPROUT-B detects chr7A:674 by its stepwise strength (\cref{sec:suppl-scan}), including SPROUT-S, whose pooled-conditional strength in \cref{tab:suppl-frozen} is 0.98.
\Cref{tab:suppl-paired} gives the paired differences in agreement between the largest and the smallest encoder of a family and between FoMo4Wheat and DINOv2 of the same size.

\begin{table*}[ht]
  \centering
  \scriptsize
  \renewcommand{\arraystretch}{0.88}
  \setlength{\tabcolsep}{3.0pt}
  \begin{tabular}{@{}l r rr r rrr@{}}
    \toprule
    & & \multicolumn{2}{c}{Agreement $\uparrow$} & & \multicolumn{3}{c}{Pooled-cond.\ $\uparrow$} \\
    \cmidrule(lr){3-4} \cmidrule(l){6-8}
    Encoder & $R^2 \uparrow$ & Unseen & 2019 & Loci & B1 & Wax & 7A \\
    \midrule
    DINOv2-S & 0.311 & 11.83 & 13.62 & 12 & 7.43 & 1.10 & 1.46 \\
    DINOv2-B & 0.315 & 12.05 & 13.99 & 9 & 7.75 & 1.08 & 1.88 \\
    DINOv2-L & 0.329 & 12.31 & 14.07 & 10 & 7.82 & 1.23 & 2.01 \\
    DINOv2-G & 0.339 & 12.59 & 14.34 & 9 & \textbf{8.03} & 1.20 & 2.18 \\
    \addlinespace[2pt]
    DINOv3-S & 0.315 & 12.17 & 13.54 & 7 & 7.54 & 1.12 & 1.80 \\
    DINOv3-B & 0.319 & 12.51 & 13.98 & 9 & 7.75 & 1.15 & 1.84 \\
    DINOv3-L & 0.339 & 12.46 & 14.14 & 8 & 7.95 & 1.24 & 2.20 \\
    DINOv3-H+ & 0.339 & 12.75 & 14.29 & 9 & 7.98 & 1.29 & \textbf{2.40} \\
    DINOv3-7B & \textbf{0.356} & \textbf{12.81} & \textbf{14.54} & 8 & 7.99 & 1.32 & 2.09 \\ %
    \addlinespace[2pt]
    FoMo4Wheat-B & 0.326 & 12.14 & 14.08 & 10 & 7.31 & 1.36 & 1.09 \\ %
    FoMo4Wheat-L & 0.324 & 12.04 & 13.86 & 10 & 7.55 & 1.25 & 1.31 \\ %
    FoMo4Wheat-G & \textbf{0.356} & 12.79 & 14.34 & 9 & 7.91 & 1.41 & 1.51 \\ %
    \addlinespace[2pt]
    BioCLIP-B & 0.304 & 11.77 & 13.66 & 8 & 7.26 & 1.13 & 1.65 \\
    BioCLIP~2-L & 0.322 & 12.05 & 14.00 & 8 & 7.57 & 1.09 & 1.73 \\
    BioCLIP~2.5-H & 0.339 & 12.27 & 14.27 & 9 & 7.59 & 1.12 & 1.75 \\
    \addlinespace[2pt]
    MAE-B & 0.284 & 11.39 & 13.56 & 8 & 7.47 & 1.18 & 1.03 \\
    MAE-L & 0.301 & 11.76 & 13.91 & 7 & 7.54 & 1.27 & 1.24 \\
    MAE-H & 0.308 & 11.77 & 13.98 & 10 & 7.42 & 1.30 & 1.25 \\
    \addlinespace[2pt]
    Web-MAE-L & 0.280 & 11.37 & 13.39 & 8 & 7.32 & 1.14 & 1.02 \\
    Web-MAE-H & 0.295 & 11.58 & 13.51 & 7 & 7.41 & 1.18 & 1.23 \\
    Web-MAE-1B & 0.298 & 11.64 & 13.78 & 8 & 7.29 & 1.30 & 1.31 \\ %
    Web-MAE-2B & 0.314 & 11.74 & 13.77 & 9 & 7.27 & 1.35 & 1.44 \\ %
    Web-MAE-3B & 0.313 & 11.80 & 13.83 & 8 & 7.17 & 1.30 & 1.44 \\ %
    \addlinespace[2pt]
    MetaCLIP~2-S & 0.282 & 11.18 & 13.16 & 7 & 7.45 & 1.06 & 1.37 \\
    MetaCLIP~2-B & 0.301 & 11.38 & 13.38 & 7 & 7.66 & 1.08 & 1.45 \\
    MetaCLIP~2-L & 0.313 & 11.61 & 13.65 & 9 & 7.64 & 1.10 & 1.47 \\
    MetaCLIP~2-H & 0.311 & 11.36 & 13.45 & 9 & 7.49 & 1.16 & 1.61 \\
    MetaCLIP~2-G & 0.303 & 11.25 & 13.38 & 9 & 7.34 & 1.16 & 1.58 \\ %
    \addlinespace[2pt]
    SPROUT-S & 0.282 & 11.51 & 13.25 & 8 & 7.40 & 1.28 & 0.98 \\
    SPROUT-B & 0.289 & 11.43 & 13.24 & 6 & 7.37 & 1.32 & 0.62 \\ %
    SPROUT-L & 0.313 & 12.06 & 13.67 & 9 & 7.45 & \textbf{1.42} & 1.06 \\
    \addlinespace[2pt]
    LeJEPA-S & 0.293 & 11.64 & 13.55 & 7 & 7.13 & 1.16 & 1.05 \\
    LeJEPA-B & 0.303 & 11.37 & 13.93 & 8 & 7.25 & 1.10 & 1.07 \\
    \addlinespace[2pt]
    SAM~3 & 0.316 & 11.77 & 13.71 & 8 & 7.60 & 1.17 & 1.88 \\ %
    \midrule
    DINOv2-S, untrained & 0.240 & 7.81 & 8.30 & 2 & 6.69 & 0.80 & 0.39 \\
    DINOv2-S, genotype-permuted & $-0.064$ & $-0.01$ & 0.64 & 0 & 0.58 & 0.52 & 0.32 \\
    Colour and texture & 0.262 & 10.29 & 11.10 & 7 & 7.13 & 1.28 & 0.50 \\ %
    \bottomrule
  \end{tabular}
  \caption{%
    \textbf{Genomic prediction, agreement, detected loci and scan strengths of the 34 frozen encoders and three baselines.}
    Columns list whole-season five-fold genomic prediction $R^2$, 16-direction agreement on the 30 unseen genotypes and in 2019, and the number of loci detected in each encoder's own scan.
    The last three columns give the pooled-conditional strengths (\cref{sec:suppl-scan}) plotted in \cref{fig:scaling}d--f at the B1 locus chr5A:698, the mean of the three wax-associated loci chr3A:608, chr2B:1 and chr2D:9, and chr7A:674, where values above 1 pass the threshold. %
    The highest value of each column among the frozen encoders is in bold, except for the locus counts, whose small differences do not rank encoders (\cref{sec:discussion}).%
  }
  \label{tab:suppl-frozen}
\end{table*}

\begin{table}[ht]
  \centering
  \scriptsize
  \setlength{\tabcolsep}{2.4pt}
  \begin{tabular}{@{}l ll@{}}
    \toprule
    Difference & Unseen $[95\%\ \text{CI}]$ & $2019\ [95\%\ \text{CI}]$ \\
    \midrule
    DINOv2-G $-$ DINOv2-S & $+0.76\ [0.43, 1.16]$ & $+0.72\ [0.52, 0.97]$ \\
    DINOv3-7B $-$ DINOv3-S & $+0.64\ [0.31, 1.09]$ & $+1.00\ [0.75, 1.30]$ \\ %
    SPROUT-L $-$ SPROUT-S & $+0.55\ [0.26, 1.04]$ & $+0.42\ [0.18, 0.70]$ \\
    LeJEPA-B $-$ LeJEPA-S & $-0.27\ [-0.50, 0.07]$ & $+0.38\ [0.22, 0.54]$ \\
    \addlinespace[2pt]
    FoMo4Wheat-B $-$ DINOv2-B & $+0.08\ [-0.54, 0.57]$ & $+0.09\ [-0.13, 0.31]$ \\
    FoMo4Wheat-L $-$ DINOv2-L & $-0.27\ [-0.81, 0.20]$ & $-0.21\ [-0.49, 0.03]$ \\
    FoMo4Wheat-G $-$ DINOv2-G & $+0.20\ [-0.23, 0.48]$ & $0.00\ [-0.16, 0.18]$ \\
    \bottomrule
  \end{tabular}
  \caption{%
    \textbf{Paired differences in agreement between encoder sizes and between FoMo4Wheat and DINOv2.}
    The table reports paired differences in 16-direction agreement on the 30 unseen genotypes and in 2019 between encoders from \cref{tab:suppl-frozen}, with 95\% intervals from 1,000 paired bootstrap resamples of genotypes.%
  }
  \label{tab:suppl-paired}
\end{table}

\begin{figure*}[t]
  \centering
  \includegraphics[width=\textwidth]{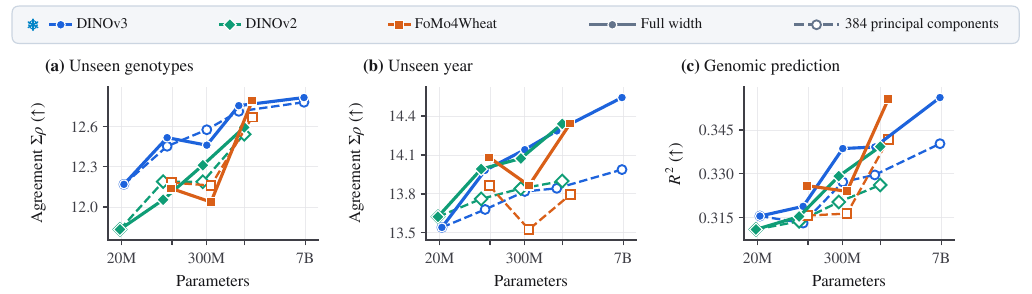}
  \caption{%
    \textbf{Agreement and genomic prediction of the DINOv3, DINOv2 and FoMo4Wheat encoders at full embedding width and at 384 principal components.}
    The panels plot 16-direction agreement on the 30 unseen genotypes~\textbf{(a)} and in 2019~\textbf{(b)} and whole-season five-fold genomic prediction $R^2$~\textbf{(c)} against the number of parameters, as in \cref{fig:scaling}a--c. %
    Filled points show the full embedding as in \cref{fig:scaling}, and open points show the embedding reduced to its 384 leading principal components.
    The two points coincide for DINOv2-S and DINOv3-S, whose embeddings have 384 dimensions.%
  }
  \label{fig:suppl-width}
\end{figure*}

\paragraph{Encoder size at equal embedding width.}
Within a family, a larger encoder also has a wider embedding, from 384 dimensions for DINOv2-S and DINOv3-S to 1,536 for DINOv2-G and 4,096 for DINOv3-7B\@. %
To test whether the wider embedding alone explains the gains with size, \cref{fig:suppl-width} repeats the evaluation of \cref{tab:suppl-frozen} on the 384 leading principal components of each encoder's field-corrected embeddings, fitted without the plots of 2019 and of the 30 unseen genotypes.
At equal width, the largest encoder still exceeds the smallest in agreement on unseen genotypes by $+0.71$ $[0.36, 1.07]$ for DINOv2 and $+0.61$ $[0.33, 0.99]$ for DINOv3, against $+0.76$ and $+0.64$ at full width, with paired bootstrap intervals as in \cref{tab:suppl-paired}.
In 2019 it exceeds the smallest by $+0.28$ $[0.09, 0.52]$ and $+0.45$ $[0.24, 0.70]$, against $+0.72$ and $+1.00$.
Genomic prediction $R^2$ at 384 dimensions also rises with size, from 0.311 to 0.326 for DINOv2 and from 0.315 to 0.340 for DINOv3, against 0.339 and 0.356 for the largest encoders at full width.
FoMo4Wheat-G exceeds FoMo4Wheat-B at 384 dimensions by $+0.49$ $[0.03, 0.98]$ on unseen genotypes, against $+0.65$ at full width, but not in 2019, where the difference is $-0.07$ $[-0.28, 0.17]$ against $+0.26$. %

\paragraph{DINOv2-G and FoMo4Wheat-G across genotype draws.}
\Cref{fig:suppl-giants} compares frozen DINOv2-G and FoMo4Wheat-G at chr7A:674 and the three wax-associated loci on ten random draws of 80\% of the 308 scanned genotypes.
Its reduced scan encodes one image per plot in each span of 125 degree days and fits the $G$ directions in one fixed window per locus, from 1,000 to 1,500 degree days for chr7A:674 and chr2B:1 and from 500 to 1,000 for chr2D:9 and chr3A:608.
With the B1 locus as a covariate, it reports the largest strength over the blocks of 8, 16 and 32 directions, each against its own threshold from 1,000 permutations.
FoMo4Wheat-G exceeds DINOv2-G in all ten draws at chr2D:9 and chr3A:608, in four at chr2B:1 and in two at chr7A:674.

\paragraph{Frozen encoders.}
Each frozen encoder is a public checkpoint that takes tiles resized to 224 pixels and contributes its class token, except SPROUT, which takes 256 pixels and contributes the mean of its 256 bottleneck tokens, and SAM~3~\cite{carionSAM3Segment2026}, which takes 336 pixels and contributes the mean of its 576 patch tokens.
The DINOv2~\cite{oquabDINOv2LearningRobust2024} rows use the checkpoints with four register tokens~\cite{darcetVisionTransformersNeed2024}, and the LeJEPA~\cite{balestrieroLeJEPAProvableScalable2025} rows use ViT-S/16 and ViT-B/16 weights trained by OK-AI on ImageNet-1K\@.
SPROUT encodes clean images without added noise at a fixed diffusion time step of 10 for SPROUT-S, 0 for SPROUT-B and 200 for SPROUT-L, selected by the rule of its authors~\cite{xiangSPROUTScalableDiffusion2026}.
The main text names three consecutive releases from one group together as BioCLIP~2, and the rows give each release its own name, with BioCLIP~\cite{stevensBioCLIPVisionFoundation2024} at the Base size, BioCLIP~2~\cite{guBioCLIP2Emergent2025} at the Large size and BioCLIP~2.5 at the Huge size.
The other five families in \cref{tab:suppl-frozen} are DINOv3~\cite{simeoniDINOv32025}, FoMo4Wheat~\cite{hanFoMo4WheatReliableCrop2025}, MAE~\cite{heMaskedAutoencodersAre2022}, Web-MAE~\cite{fanScalingLanguageFreeVisual2025} and MetaCLIP~2~\cite{chuangMetaCLIP22025}.

\paragraph{Baselines.}
Genotype-permuted DINOv2-S assigns each plot's season of frozen DINOv2-S embeddings to another plot of the same split, environment and frame count.
Untrained versions of all 34 backbones reach agreement of 5.03 to 8.97 on unseen genotypes and 5.66 to 10.56 in 2019, genomic prediction $R^2$ of 0.170 to 0.249 and one to four loci, all below every pretrained encoder, and none detects chr7A:674.
The colour and texture statistics are 50 hand-crafted features computed on the same tiles with the same brightness gains as the encoders.
The 32 colour statistics summarize the R, G and B channels, chromatic coordinates, hue, saturation, value, excess green and luma.
The 18 texture statistics summarize gradient magnitude, the Laplacian and Gabor energy across four orientations and three image scales.

\section{Training recipes and training length}
\label{sec:suppl-sizes}

\paragraph{Training.}
The recipes of DINOv2~\cite{oquabDINOv2LearningRobust2024} and LeJEPA~\cite{balestrieroLeJEPAProvableScalable2025} train ViT-S/14 with four register tokens~\cite{darcetVisionTransformersNeed2024}, from scratch or by fine-tuning DINOv2-S (\cref{sec:exp-ssl}).
Both cut each training sample, a 320-pixel square of a frame, into two global crops of 224 pixels and eight local crops with the augmentations of DINOv2.
Both recipes train without the images of the 30 unseen genotypes and of 2019.
The DINOv2 recipe uses a batch size of 256 samples and the LeJEPA recipe uses 128, and both train for 22,000 steps, or for 220,000 steps on a ten-times-longer schedule.
\Cref{tab:suppl-ssl} reports the trained encoders at 22,000 steps.
Among the twelve runs without $\mathcal{L}_{\text{agree}}$, the mean pooled-conditional strength over the wax-associated loci is at least 1.25, the chr7A:674 strength exceeds 1 only in one run fine-tuned under the LeJEPA recipe, at 1.09, and the highest 2019 agreement of the six fine-tuned runs is 13.33.

\begin{figure*}[t]
  \centering
  \includegraphics[width=\textwidth]{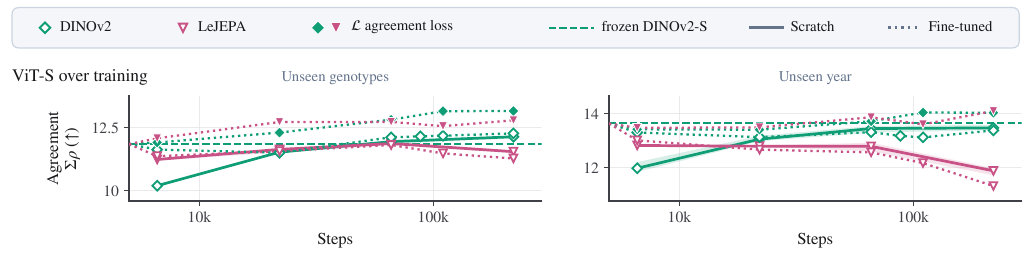}
  \caption{%
    \textbf{Agreement over training steps under the DINOv2 and LeJEPA recipes.}
    The curves track 16-direction agreement on the 30 unseen genotypes and in 2019.
    Solid curves show ViT-S trained from scratch to 220,000 steps as the mean and range of three runs.
    Dotted curves show single runs of ViT-S fine-tuned from DINOv2-S to 220,000 steps, with filled points for the runs using $\mathcal{L}_{\text{agree}}$ and open points for the runs without it.
    A dashed line shows frozen DINOv2-S.%
  }
  \label{fig:suppl-steps}
\end{figure*}

\begin{table}[ht]
  \centering
  \footnotesize
  \setlength{\tabcolsep}{2.6pt}
  \begin{tabular}{@{}l r rrr rrr@{}}
    \toprule
    & & & \multicolumn{2}{c}{Agreement $\uparrow$} & \multicolumn{3}{c}{Strength $\uparrow$} \\
    \cmidrule(lr){4-5} \cmidrule(l){6-8}
    ViT-S, 22,000 steps & Runs & $R^2 \uparrow$ & Unseen & 2019 & B1 & Wax & 7A \\
    \midrule
    \rowcolor{linkblue!8}
    DINOv2-S, frozen & -- & 0.311 & 11.83 & 13.62 & 7.43 & 1.10 & 1.46 \\ %
    \midrule
    \multicolumn{8}{@{}l}{\emph{From scratch}} \\
    DINOv2 recipe & 3 & 0.286 & 11.29 & 12.83 & 7.27 & 1.34 & 0.77 \\
    LeJEPA recipe & 3 & 0.303 & 11.64 & 12.94 & 7.79 & 1.33 & 0.70 \\
    \midrule
    \multicolumn{8}{@{}l}{\emph{Fine-tuned from DINOv2-S}} \\
    DINOv2 recipe & 3 & 0.292 & 11.54 & 13.15 & 7.76 & 1.29 & 0.76 \\
    \quad + Barlow Twins & 1 & 0.258 & 12.47 & 13.35 & 6.23 & 1.07 & 0.56 \\
    \addlinespace[2pt]
    LeJEPA recipe & 3 & 0.289 & 11.36 & 12.64 & 8.24 & 1.30 & 0.88 \\
    \quad + Barlow Twins & 1 & 0.277 & 12.57 & 13.75 & 6.47 & 1.25 & 0.92 \\
    \bottomrule
  \end{tabular}
  \caption{%
    \textbf{Single-plot training of ViT-S for 22,000 steps.}
    The table reports five-fold genomic prediction $R^2$, 16-direction agreement on the 30 unseen genotypes and in 2019, and the pooled-conditional strengths (\cref{sec:suppl-scan}) as in \cref{fig:ssl}, each as the mean across the runs of a row.
    Runs that collapsed are excluded.
    Strengths are shown at the B1 locus chr5A:698, the mean of the three wax-associated loci and chr7A:674, where a strength above 1 passes the threshold.%
  }
  \label{tab:suppl-ssl}
\end{table}

\paragraph{Longer schedule.}
Trained from scratch on the 220,000-step schedule, ViT-S under the DINOv2 recipe raises 2019 agreement in all three runs, from 12.97--13.17 at the 22,000-step checkpoint of that schedule to 13.38--13.58 at 220,000 steps (\cref{fig:suppl-steps}).
At 220,000 steps these runs reach genomic prediction $R^2$ of 0.315 to 0.319 and unseen-genotype agreement of 12.06 to 12.16, compared with 0.311 and 11.83 on frozen DINOv2-S\@.
In the pooled-conditional test of \cref{fig:ssl}, their means over the three wax-associated loci reach 1.52 to 1.62, above the 1.42 of SPROUT-L, the highest of any frozen encoder (\cref{tab:suppl-frozen}).
Their chr7A:674 strengths of 1.15 to 1.19 pass the threshold but stay below the 1.46 of frozen DINOv2-S\@.
Under the LeJEPA recipe, 2019 agreement reaches 12.59 to 12.91 at 66,000 steps and falls to 11.70 to 11.97 at 220,000 steps.

\section{Planted effects and nulls}
\label{sec:suppl-planted}

\paragraph{Image plantings.}
In each of the eight image draws of \cref{fig:planted}, the edits of \cref{sec:suppl-settings} are planted at three markers into the frames that frozen DINOv2-G and FoMo4Wheat-G encode.
Each edit lasts 100 or 400 degree days and falls early, in the middle or late in the season.
Because the frames are real, the scans also detect loci that were not planted.
Apart from seven detections, these are loci that the same encoder detects without planted effects or other detected loci that the planted markers avoid (\cref{sec:suppl-settings}).
These seven detections, one on DINOv2-G and six on FoMo4Wheat-G, have strengths of 1.01 to 1.12.

\paragraph{Direction sets on DINOv2-G.}
The comparison of direction sets in \cref{fig:planted}b uses the seven draws scanned with all four direction sets of DINOv2-G, planting 21 edits in total, and every detected edit falls in its planted window.
The whole-season window on its own is held to the same family-wise threshold as the scan over all 516 windows.
It detects 6 of the 21 edits with the $G$ directions, 3 with PCA, 2 with PCH and 1 with the $G{\times}E$ directions, and every edit it detects lasts 400 degree days.

\paragraph{Null scans.}
A null scan repeats the scan of the frames without planted effects, but replaces every block of directions by a relatedness-preserving permutation draw that uses the same genotype order in all blocks.
Sharing the order keeps the kinship and the correlation between blocks while breaking every association with a marker.
In all, 120 null scans are run, 24 on FoMo4Wheat-G and 24 on each of the four direction sets of DINOv2-G\@.
Two of them make a false detection, one with the $G$ directions and one with the $G{\times}E$ directions.
Since each scan's family-wise threshold allows a false detection in 5\% of null scans, 6 would be expected.

\paragraph{Planted spans that no single interval covers.}
In \cref{fig:planted}c, grey marks the planted spans that none of the 51 single-interval windows covers.
The images of these spans fall between intervals, so only windows that span several intervals include them.

\begin{figure*}[t]
  \centering
  \includegraphics[width=\textwidth]{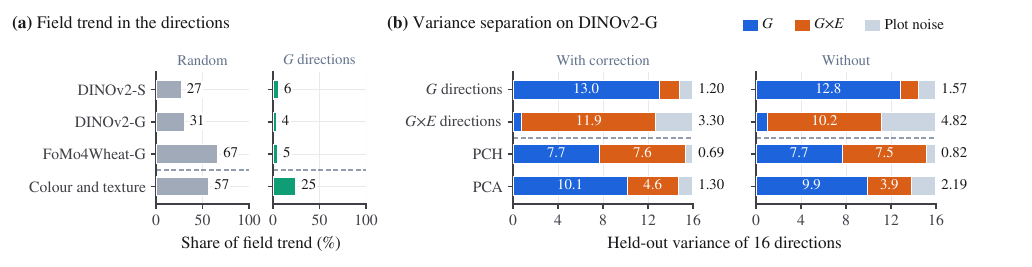}
  \caption{%
    \textbf{Field trend along the directions and held-out variance without the field correction.}
    \textbf{(a)}~Median share of field trend in the variance of the uncorrected whole-season features along 200 random directions and along the 16 leading $G$ directions fitted with the correction.
    \textbf{(b)}~Held-out variance split of \cref{fig:validation}a on DINOv2-G with the correction and rerun without it, with the plot noise printed beside each bar.%
  }
  \label{fig:suppl-field}
\end{figure*}

\section{\texorpdfstring{\boldmath$G$}{G} directions against PCA and PCH}
\label{sec:suppl-pch}

Every direction set in \cref{fig:validation} and \cref{tab:directions} is fitted on the same noise-whitened seasonal window features (\cref{sec:genetic-directions}), so only the criterion that selects the directions differs.
PCA centres these whitened features within each environment, averages each genotype over its environments and takes the leading principal components of the means.
PCH~\cite{ottPrincipalComponentsApproachBased1999} solves the eigenproblem of \cref{sec:genetic-directions} across lots within each environment rather than across environments, and random directions draw fixed Gaussian vectors in the whitened cell span.
PCA and PCH therefore receive the same field correction, date centring, alignment by developmental time and noise whitening as the $G$ directions, and PCA also averages out part of the interaction and plot noise across environments.
Earlier work~\cite{kirchlerTransferGWASGWASImages2022,rakowskiTransferGWAST1weightedBrain2024} takes the principal components of image embeddings directly.

\paragraph{Relation to linear discriminant analysis and PCH.}
Under \cref{eq:model}, linear discriminant analysis across genotypes estimates the same directions as the eigenproblem of \cref{sec:genetic-directions}, and the two yield identical directions when every genotype is grown in every environment, cell means are centred within each environment and $\gamma = 0$~\cite{parraCorrelatedComponentsAnalysis2019}.
Its scatter also contains the product of each cell mean $m_{ge}$ with itself and therefore retains $\Sigma_{GE}$ and noise, so its eigenvalues depend on the number of environments per genotype, whereas without the ridge the eigenvalue of the $G$ directions is $\rho(w)$.
PCH maximizes the heritability along $w$~\cite{ottPrincipalComponentsApproachBased1999}, and across environments its criterion is the right-hand side of \cref{eq:rho}.
Across the two lots of an environment, as fitted here, the covariance between the means of a genotype estimates $\Sigma_G + \Sigma_{GE}$ (\cref{sec:suppl-method}), so PCH counts the interaction as genetic.

\paragraph{Held-out variance split.}
For the held-out variance of \cref{fig:validation}a and \cref{tab:directions}, the directions are refitted on the genotypes of four of the five folds (\cref{sec:suppl-settings}) and evaluated on the lot means of the fifth (\cref{sec:suppl-method}).
Along each refitted direction, cross-products pooled across all five held-out folds and environment pairs estimate the lot-mean variance and the covariances of a genotype's lot means within and across environments.
Dividing by each direction's lot-mean variance gives the genetic share from the cross-environment covariance, the interaction share from the within-environment minus the cross-environment covariance, and the plot-noise share as the remainder.
Summing each share over the $k$ leading directions gives the units of genetic effect, interaction and plot noise reported for held-out genotypes.

\begin{table}[ht]
  \centering
  \scriptsize
  \renewcommand{\arraystretch}{0.90}
  \setlength{\tabcolsep}{3.0pt}
  \begin{tabular}{@{}l rrr rrr@{}}
    \toprule
    & \multicolumn{3}{c}{Held-out variance (of $k$)} & \multicolumn{3}{c}{Loci} \\
    \cmidrule(lr){2-4} \cmidrule(l){5-7}
    Directions & $G \uparrow$ & $G{\times}E \downarrow$ & noise & S & G & F \\
    \midrule
    \multicolumn{7}{@{}l}{\emph{$k = 8$ directions}} \\
    Random directions & 1.70 & 5.33 & 0.98 & 1 & 1 & 1 \\
    PCA & 5.86 & 1.71 & 0.43 & 2 & 3 & 2 \\
    PCH & 4.27 & 3.51 & 0.22 & 2 & 2 & 2 \\
    $G{\times}E$ directions & 0.18 & 6.19 & 1.63 & 0 & 0 & 0 \\ %
    \rowcolor{linkblue!8}
    \textbf{\boldmath$G$ directions} & \textbf{7.04} & \textbf{0.64} & 0.32 & 2 & 5 & 4 \\
    \midrule
    \multicolumn{7}{@{}l}{\emph{$k = 16$ directions}} \\
    Random directions & 3.14 & 10.87 & 1.99 & 1 & 1 & 1 \\
    PCA & 10.14 & 4.55 & 1.30 & 1 & 4 & 4 \\
    PCH & 7.70 & 7.61 & 0.69 & 2 & 2 & 2 \\
    $G{\times}E$ directions & 0.78 & 11.92 & 3.30 & 0 & 0 & 0 \\ %
    \rowcolor{linkblue!8}
    \textbf{\boldmath$G$ directions} & \textbf{12.99} & \textbf{1.81} & 1.20 & 4 & 5 & 4 \\
    \midrule
    \multicolumn{7}{@{}l}{\emph{$k = 32$ directions}} \\
    Random directions & 6.75 & 21.40 & 3.85 & 1 & 1 & 1 \\
    PCA & 17.06 & 11.29 & 3.65 & 3 & 2 & 1 \\
    PCH & 14.32 & 15.70 & 1.98 & 2 & 3 & 2 \\
    $G{\times}E$ directions & 1.92 & 22.99 & 7.09 & 0 & 0 & 0 \\ %
    \rowcolor{linkblue!8}
    \textbf{\boldmath$G$ directions} & \textbf{22.76} & \textbf{5.30} & 3.94 & 2 & 2 & 3 \\
    \bottomrule
  \end{tabular}
  \caption{%
    \textbf{Held-out variance and locus counts of the $G$ directions, PCA, PCH and random directions.}
    Five-fold held-out variance of $k$ directions on DINOv2-G splits into genetic, interaction and plot-noise components, with $k = 16$ plotted in \cref{fig:validation}a.
    Locus counts come from whole-season joint tests of the $k$ directions of DINOv2-S (S), DINOv2-G (G) and FoMo4Wheat-G (F), each given the other detected loci, on the 309 genotypes of the fit that have marker data.
    In each group of rows, the highest genetic variance and the lowest interaction variance are in bold.%
  }
  \label{tab:directions}
\end{table}

The sums in \cref{fig:validation}b run over the directions that a sequential permutation test retains.
At each step, among linear combinations of the 16 directions that are uncorrelated with those already retained, the test selects the one that the markers predict best.
It compares that combination's $R^2$ with the 95th percentile of the $R^2$ at that step under genotype permutations and stops at the first step that fails.
The summed $R^2$ adds the $R^2$ of the retained directions, each at most 1, so it is at most 16.
Unlike the pooled $R^2$ (\cref{sec:suppl-settings}), it does not change when the directions are rescaled.

\paragraph{Without the field correction.}
Along the $G$ directions, little of the variance is the field trend that the correction of \cref{sec:suppl-settings} removes.
On DINOv2-S, DINOv2-G and FoMo4Wheat-G, the subtracted field terms have a median of 4\% to 6\% of the variance of the uncorrected whole-season features along the 16 leading $G$ directions, against 27\% to 67\% along 200 random directions (\cref{fig:suppl-field}a).
On the colour and texture statistics they have 25\% against 57\%.
When the held-out variance split on DINOv2-G is rerun without the correction, genetic effects still explain 12.85 of 16 variance units along the $G$ directions, against 12.99, and plot noise rises from 1.20 to 1.57 (\cref{fig:suppl-field}b).
Plot noise rises more for PCA, from 1.30 to 2.19, and for the $G{\times}E$ directions, from 3.30 to 4.82, and less for PCH, from 0.69 to 0.82.

\section{Reference traits and the 7A locus}
\label{sec:suppl-wapo}

\paragraph{Out-of-fold linear patch attribution.}
The patch projection localizes the visual effect of a locus within a frame.
It works on the patch-mean output of an encoder, the mean of its patch tokens after the final normalization, because a linear direction fitted on date-centred patch means splits exactly into a contribution from each patch of a frame.
In each of five folds of genotypes, a kinship mixed model fitted on the other four folds estimates how far the patch means shift per copy of the counted allele, with the B1 locus chr5A:698 as a covariate for every other locus.
The direction is this shift weighted by the inverse plot noise and oriented so that genotypes with two copies score higher than those with none.
Projecting the date-centred patch tokens of the held-out genotypes onto the direction gives a map over the patches of each frame, and the top-1\% score of a frame averages its strongest 1\% of patches.
The $|t|$ statistic tests the held-out genotype means of these scores against the dosage of the locus in the same mixed model.
The 25 control markers are sampled by the planted-marker rule (\cref{sec:suppl-settings}) and pass through the same folds with the B1 locus as a covariate, so the 95th percentile of their $|t|$ is the control level of \cref{fig:looks}b.
At the two wax-associated loci that \cref{fig:looks} does not show, the top-1\% $|t|$ on DINOv2-G and FoMo4Wheat-G is 5.7 and 4.1 at chr2B:1 and 3.2 and 3.5 at chr3A:608.

\paragraph{The 7A locus and spikelet number.}
The 7A tests of \cref{fig:looks}c use the 281 genotypes that have records of spikelet number~\cite{muqaddasiTaAPOA1OrthologRice2019} and 26 other traits and are typed for the intragenic marker~\cite{muqaddasiTaAPOA1OrthologRice2019} in WAPO-A1~\cite{kuzayWAPOA1CausalGene2022}.
The 26 other traits are 14 traits from published multi-environment studies of these genotypes~\cite{muqaddasiTaAPOA1OrthologRice2019,schulthessRolesPleiotropyClose2017,muqaddasiGeneticPhysicalMapping2017,muqaddasiProspectsGWASPredictive2020,kollersWholeGenomeAssociation2013,kollersGeneticArchitectureResistance2013,zankeGeneticArchitectureMain2014,zankeWholeGenomeAssociation2014,zankeAnalysisMainEffect2015} and 12 plot-level traits.
The published traits are ear length, flowering time, heading date, plant height, three measures of Fusarium head blight, Septoria tritici blotch, anther extrusion, grain yield, thousand-kernel weight and grain protein, starch and hardness.
The plot-level traits are heading, height, leaf wax, flag-leaf length and width, adjusted plot yield and grain protein, the season maxima of ear count, canopy cover and height, and the developmental times at which the canopy and flag-leaf senescence scores first reach 5 of 10.
Spikelet number differs between the two alleles of the 7A marker, so adding it as a covariate lowers the chr7A:674 strength even if the directions do not capture spikelet number.
Within-dosage shuffles permute spikelet number among genotypes of equal 7A dosage, keeping its link to the locus while breaking its link to the directions, to measure the drop expected without that link.
On frozen DINOv2-G, 20 within-dosage shuffles reduce the chr7A:674 strength of 1.71 to a median of 1.58 and a minimum of 1.49 (\cref{fig:looks}c).
Adding all 26 other traits together reduces the strength from 1.71 to 1.48, while adding each trait individually gives values from 1.63 to 1.87.
Shuffling those 26 traits across genotypes yields a median strength of 1.52 and a minimum of 1.19 over 20 shuffles.

\paragraph{7A across encoders.}
Unlike the GWAS, the whole-season chr7A:674 test across encoders also includes genotypes grown in a single environment.
It therefore uses the 310 genotypes that have marker data, a plot in 2016--2018 and records of spikelet number, ear length and flowering time.
In this whole-season test, chr7A:674 exceeds 1 on 15 of the 34 encoders, including all four DINOv2 and all five DINOv3 encoders.
The scans over windows detect it on 33 (\cref{sec:suppl-encoders}), since a whole-season test can dilute an effect visible during part of the season (\cref{sec:scan}).
On each of the 15, spikelet number as a covariate lowers it below all 20 within-dosage shuffles.

\paragraph{Leaf-wax scores and the wax-associated loci.}
On the 299 genotypes with marker data and complete records of the 15 published traits, the seven plot-level traits from heading to grain protein and four diagnostic markers, a joint whole-season test of the 16 leading $G$ directions of frozen DINOv2-S given the other detected loci yields scan strengths of 0.78 at chr2B:1 and 0.78 at chr2D:9.
Adding leaf-wax scores as a covariate lowers those scan strengths to 17\% and 68\% of their unadjusted values, below all ten controls that shuffle leaf-wax scores among genotypes of equal dosage at the locus.

\section{The cross-environment agreement loss}
\label{sec:suppl-agree}

\begin{table}[t]
  \centering
  \footnotesize
  \setlength{\tabcolsep}{5pt}
  \begin{tabular}{@{}l rrrr@{}}
    \toprule
    & & \multicolumn{2}{c}{Agreement $\uparrow$} & \\
    \cmidrule(lr){3-4}
    ViT-S & $R^2 \uparrow$ & Unseen & 2019 & Loci \\
    \midrule
    \rowcolor{linkblue!8}
    DINOv2-S, frozen & 0.311 & $11.83\phantom{^*}$ & $13.62\phantom{^*}$ & 12 \\
    \midrule
    \multicolumn{5}{@{}l}{\emph{Fine-tuned from DINOv2-S}} \\
    DINOv2 recipe & 0.293 & $11.47\phantom{^*}$ & $12.99\phantom{^*}$ & 8 \\
    \quad + Barlow Twins & 0.258 & $12.47^*$ & $13.35\phantom{^*}$ & 6 \\
    \quad + Barlow Twins, shuffled & 0.301 & $11.57\phantom{^*}$ & $13.07\phantom{^*}$ & 6 \\
    \quad + Pearson & 0.261 & $12.09\phantom{^*}$ & $12.75\phantom{^*}$ & 4 \\
    \quad + Pearson, shuffled & 0.291 & $11.74\phantom{^*}$ & $13.13\phantom{^*}$ & 8 \\
    \quad $10\times$ steps & 0.298 & $12.26\phantom{^*}$ & $13.36\phantom{^*}$ & 10 \\
    \quad + Barlow Twins, $10\times$ & 0.238 & $13.15^*$ & $14.02^*$ & 3 \\
    \addlinespace[2pt]
    LeJEPA recipe & 0.285 & $11.20\phantom{^*}$ & $12.71\phantom{^*}$ & 8 \\
    \quad + Barlow Twins & 0.277 & $12.57^*$ & $13.75^*$ & 7 \\
    \quad + Barlow Twins, shuffled & 0.289 & $10.93\phantom{^*}$ & $13.13^*$ & 6 \\
    \quad + Pearson & 0.271 & $12.07^*$ & $13.42^*$ & 9 \\
    \quad + Pearson, shuffled & 0.288 & $11.06\phantom{^*}$ & $12.77\phantom{^*}$ & 5 \\
    \quad $10\times$ steps & 0.284 & $11.26\phantom{^*}$ & $11.30\phantom{^*}$ & 7 \\
    \quad + Barlow Twins, $10\times$ & 0.294 & $12.78^*$ & $14.09^*$ & 7 \\
    \midrule
    \multicolumn{5}{@{}l}{\emph{From scratch}} \\
    DINOv2 recipe & 0.284 & $11.37\phantom{^*}$ & $12.79\phantom{^*}$ & 6 \\
    \quad + Barlow Twins & 0.269 & $12.16^*$ & $12.97\phantom{^*}$ & 7 \\
    \quad + Barlow Twins, shuffled & 0.266 & $10.41^*$ & $12.05^*$ & 6 \\
    \quad + Pearson & 0.246 & $10.08^*$ & $11.10^*$ & 2 \\
    \quad + Pearson, shuffled & 0.273 & $10.68^*$ & $12.18^*$ & 6 \\
    \quad $10\times$ steps & 0.316 & $12.06\phantom{^*}$ & $13.38\phantom{^*}$ & 9 \\
    \quad + Barlow Twins, $10\times$ & 0.244 & $12.77^*$ & $14.06^*$ & 5 \\
    \addlinespace[2pt]
    LeJEPA recipe & 0.303 & $11.80\phantom{^*}$ & $13.09\phantom{^*}$ & 9 \\
    \quad + Barlow Twins & 0.291 & $12.42^*$ & $13.66^*$ & 7 \\
    \quad + Barlow Twins, shuffled & 0.306 & $11.61\phantom{^*}$ & $13.03\phantom{^*}$ & 7 \\
    \quad + Pearson & 0.286 & $11.94\phantom{^*}$ & $13.24\phantom{^*}$ & 9 \\
    \quad + Pearson, shuffled & 0.302 & $11.62\phantom{^*}$ & $13.34^*$ & 9 \\
    \quad $10\times$ steps & 0.299 & $11.55\phantom{^*}$ & $11.97\phantom{^*}$ & 8 \\
    \quad + Barlow Twins, $10\times$ & 0.287 & $12.77^*$ & $13.81^*$ & 6 \\
    \bottomrule
  \end{tabular}
  \caption{%
    \textbf{Training of ViT-S with cross-environment agreement losses.}
    Columns report whole-season five-fold genomic prediction $R^2$, 16-direction agreement on unseen genotypes and in 2019, and detected loci.
    Each trained row is a single run.
    An asterisk marks agreement that differs from the single-plot base, trained with the same initialization, recipe and number of steps without a cross-environment agreement loss, with a 95\% genotype-bootstrap interval of the paired difference that excludes zero.
    The $10\times$ rows are evaluated at 220,000 steps of the longer schedule instead of 22,000 steps.
    The shuffled runs train with the named loss but pair each genotype with a genotype drawn by random permutation in the other environment of each date pair.%
  }
  \label{tab:suppl-agree}
\end{table}

Each step forms $d$-dimensional feature batches $Z, Z' \in \mathbb{R}^{N \times d}$ from the same $N$ genotypes in two environments at matched developmental times.
Standardizing each coordinate $u$ across the $N$ genotypes gives empirical correlations $C_{uv} = \operatorname{corr}(Z_{\cdot u}, Z'_{\cdot v})$, and the cross-environment agreement loss is
\begin{equation}
  \mathcal{L}_{\text{agree}}
  = \frac{1}{d} \sum_{u=1}^{d} {(1 - C_{uu})}^{2}
  + \frac{\alpha}{d} \sum_{u \neq v} C_{uv}^{2}.
  \label{eq:agree}
\end{equation}
The diagonal term penalizes interaction and noise, since both lower $C_{uu}$ just as they lower $\rho$ in \cref{eq:rho}, and the off-diagonal term with $\alpha > 0$ decorrelates the axes.

\paragraph{Pairs and settings.}
A date pair matches an imaging date of one non-2019 environment with the date of nearest developmental time in another, at most 50 degree days away, when at least 64 genotypes were imaged on both dates.
Each training step draws one date pair uniformly at random along with $N = 64$ shared genotypes, taking one plot and one frame per genotype in each environment.
Row $i$ of $Z$ and $Z'$ in \cref{eq:agree} therefore corresponds to the same genotype in the two environments.
No date in 2016--2018 shares 64 imaged genotypes with any date in 2021--2022, and 2019 is held out from training, so every pair stays within one of those two periods.
The loss is added with weight $\lambda = 0.3$, and the Barlow Twins~\cite{zbontarBarlowTwinsSelfSupervised2021} form of \cref{eq:agree} sets the off-diagonal weight to $\alpha = 0.0051$.
As an alternative on the same paired batches, sliced Pearson correlation replaces the Barlow Twins loss (\cref{eq:agree}) with the negative mean Pearson correlation between the two environments along random directions, following the random-projection slicing of LeJEPA~\cite{balestrieroLeJEPAProvableScalable2025}.
Each of the two losses has a shuffled control, which trains on the same date pairs but permutes the genotypes of the second environment.
The loss acts on the projector output under the LeJEPA recipe and on the student class token under the DINOv2 recipe.

\begin{table}[t]
  \centering
  \scriptsize
  \setlength{\tabcolsep}{2.5pt}
  \begin{tabular}{@{}l l rrrrr@{}}
    \toprule
    Encoder & Input & Heading & Height & Yield & Protein & Mean \\
    \midrule
    \multicolumn{7}{@{}l}{\emph{Unseen genotypes}} \\
    DINOv2-G & Embedding & $0.71$ & $0.93$ & $0.35$ & $0.49$ & $0.62$ \\
    & $G$ directions & $0.69$ & $0.83$ & $0.19$ & $0.34$ & $0.51$ \\
    & PCA & $0.64$ & $0.78$ & $0.18$ & $0.21$ & $0.45$ \\
    & PCH & $0.61$ & $0.70$ & $0.09$ & $0.39$ & $0.45$ \\
    & Random directions & $0.19$ & $0.14$ & $0.02$ & $0.12$ & $0.12$ \\
    \addlinespace[2pt]
    FoMo4Wheat-G & Embedding & $0.73$ & $0.94$ & $0.31$ & $0.44$ & $0.60$ \\
    & $G$ directions & $0.72$ & $0.86$ & $0.23$ & $0.26$ & $0.52$ \\
    & PCA & $0.70$ & $0.78$ & $0.20$ & $0.20$ & $0.47$ \\
    & PCH & $0.67$ & $0.65$ & $0.07$ & $0.36$ & $0.44$ \\
    & Random directions & $0.14$ & $0.13$ & $0.02$ & $0.05$ & $0.08$ \\
    \addlinespace[2pt]
    -- & Markers & $0.34$ & $0.69$ & $0.11$ & $0.19$ & $0.33$ \\ %
    \midrule
    \multicolumn{7}{@{}l}{\emph{Held-out 2019}} \\
    DINOv2-G & Embedding & $0.61$ & $0.79$ & $0.11$ & $-0.10$ & $0.35$ \\
    & $G$ directions & $0.65$ & $0.81$ & $0.00$ & $0.06$ & $0.38$ \\
    & PCA & $0.61$ & $0.81$ & $-0.12$ & $-0.12$ & $0.30$ \\
    & PCH & $0.65$ & $0.71$ & $-0.14$ & $-0.19$ & $0.26$ \\
    & Random directions & $0.31$ & $0.26$ & $-0.10$ & $-0.18$ & $0.07$ \\
    \addlinespace[2pt]
    FoMo4Wheat-G & Embedding & $0.61$ & $0.77$ & $0.02$ & $-0.29$ & $0.28$ \\
    & $G$ directions & $0.64$ & $0.80$ & $0.06$ & $-0.06$ & $0.36$ \\
    & PCA & $0.60$ & $0.80$ & $-0.13$ & $-0.15$ & $0.28$ \\
    & PCH & $0.64$ & $0.60$ & $-0.14$ & $-0.20$ & $0.22$ \\
    & Random directions & $0.30$ & $0.18$ & $-0.14$ & $-0.25$ & $0.02$ \\
    \addlinespace[2pt]
    -- & Markers & $0.31$ & $0.62$ & $-0.13$ & $-0.18$ & $0.15$ \\ %
    \bottomrule
  \end{tabular}
  \caption{%
    \textbf{Trait probes on the 30 unseen genotypes.}
    The table reports held-out $R^2$ for heading, height, adjusted plot yield and grain protein on frozen DINOv2-G and FoMo4Wheat-G (\cref{fig:validation}d,e).
    The first group of rows predicts those genotypes outside 2019 from same-season images, whereas held-out 2019 predicts them in 2019 without 2019 images.
    Rows compare the full embedding, 16 $G$ directions, and 16 PCA, PCH and random directions of the whitened seasonal span against genomic best linear unbiased prediction from markers.%
  }
  \label{tab:suppl-traits}
\end{table}

\paragraph{Objectives and controls.}
\Cref{tab:suppl-agree} compares the cross-environment agreement losses and their shuffled controls with frozen DINOv2-S and with the single-plot base, which uses the same initialization and recipe without such a loss.
Fine-tuned from DINOv2-S with Barlow Twins (\cref{eq:agree}), ViT-S exceeds frozen DINOv2-S on unseen genotypes under both recipes, and the 95\% genotype-bootstrap intervals of both differences exclude zero.
Shuffling the genotypes lowers this agreement by 0.90 under the DINOv2 recipe and by 1.64 under the LeJEPA recipe, again with intervals that exclude zero.
On unseen genotypes, the shuffled Barlow Twins runs show no gain over the single-plot base, as the differences of the fine-tuned runs have intervals that include zero and both runs trained from scratch fall below it.
The gain of Barlow Twins on unseen genotypes therefore depends on pairing the same genotype across environments.
On the 220,000-step schedule, Barlow Twins raises agreement on unseen genotypes and in 2019 over the base at the same number of steps, under both recipes and both initializations.
Under the DINOv2 recipe, however, the locus count falls from 10 to 3 when fine-tuned and from 9 to 5 when trained from scratch.

\section{Downstream probes of yield and protein}
\label{sec:suppl-yield}

Ridge-regression probes compare how well the full embedding, the $G$ directions, PCA, PCH and random directions predict heading, height, adjusted plot yield and grain protein (\cref{tab:suppl-traits}).
For the same-season rows, a probe predicts the trait of a plot from the plot's own images and is fitted on the plots of the training and validation splits (\cref{sec:suppl-data}) whose genotypes have marker data, with plot traits centred within each environment and cohort (\cref{sec:suppl-settings}).
For held-out 2019, a second probe predicts the mean trait of a cell from the mean of the genotype's inputs in its other environments outside 2019 and is fitted on the cell means of the same plots, so that no 2019 image is used.
Both probes choose their ridge penalty without the unseen genotypes.
They are evaluated on the cell means of the 30 unseen genotypes by $R^2$, one minus the ratio of the residual to the total sum of squares, which is negative when a probe predicts worse than the mean.
In held-out 2019, the 95\% genotype-bootstrap intervals of yield and protein reach below zero for every input, as \cref{fig:validation}e shows for DINOv2-G\@.
The full embedding is the mean over the season's intervals of a plot's date-centred embedding, without whitening.
Scored by the correlation between predicted and measured cell means instead of $R^2$, 32 $G$ directions predict same-season yield better than 16 on 31 of the 34 frozen encoders, and the median correlation rises from 0.535 to 0.563.
For same-season protein they do so on 24 encoders, and the median correlation rises from 0.615 to 0.628.
For yield in 2019 predicted without its images, the order reverses on 26 of the 34 encoders, with a median correlation of 0.459 for 16 directions against 0.427 for 32.
\end{document}